\documentclass[letterpaper]{article} 
\usepackage{aaai2027}  
\usepackage[hyphens]{url}  
\usepackage{graphicx} 
\usepackage{natbib}  
\usepackage{caption} 
\usepackage{algorithm}
\usepackage{algorithmic}

\usepackage{graphicx}
\usepackage{booktabs}
\usepackage{amsmath,amsfonts}

\usepackage{array}
\usepackage{textcomp}

\usepackage{url}
\usepackage{verbatim}
\usepackage{graphicx}
\usepackage{cite}
\usepackage{amsmath}
\usepackage{amsthm}
\usepackage{multirow}
\usepackage{amssymb}
\usepackage{dsfont}
\usepackage{bm}
\usepackage{booktabs}
\usepackage{xcolor}
\usepackage{graphicx}
\usepackage{afterpage}
\usepackage{graphicx}
\usepackage{booktabs}
\usepackage[table]{xcolor}
\usepackage[accsupp]{axessibility}
\usepackage{newfloat}
\usepackage{listings}
\DeclareCaptionStyle{ruled}{labelfont=normalfont,labelsep=colon,strut=off} 
\floatstyle{ruled}
\newfloat{listing}{tb}{lst}{}
\floatname{listing}{Listing}

\usepackage{booktabs}

\title{Boosting Class-Incremental Learning with Vision-Language Model via Test-Time Calibration}
\author{
    Zhiping Zhou\textsuperscript{\rm 1,2,3}, 
    Hanqi Lyu\textsuperscript{\rm 1,2,3}, 
    Runhe Lai\textsuperscript{\rm 1,2,3}, 
    Yanqi Wu\textsuperscript{\rm 1,2,3}, \\
    Kanghao Chen\textsuperscript{\rm 4},
    Jiechao Guan\textsuperscript{\rm 1,3}\corresponding, 
    Ruixuan Wang\textsuperscript{\rm 1,2,3}\corresponding
}
\affiliations{

    \textsuperscript{\rm 1}School of Computer Science and Engineering, Sun Yat-sen University, Guangzhou, China\\
    \textsuperscript{\rm 2}Peng Cheng Laboratory, Shenzhen, China \\
    \textsuperscript{\rm 3}Key Laboratory of Machine Intelligence and Advanced Computing, MOE, Guangzhou, China\\
    \textsuperscript{\rm 4}Hong Kong University of Science and Technology (Guangzhou), Guangzhou, China \\
    
    \{zhouzhp28,lvhq,lairh5,wuyq268\}@mail2.sysu.edu.cn,
    kchen879@connect.hkust-gz.edu.cn,\\
    guanjch5@mail.sysu.edu.cn,
    wangruix5@mail.sysu.edu.cn
}

\begin{document}

\maketitle

\begin{abstract}
Continual learning (CL) aims to enable models to continuously acquire knowledge through sequential tasks. Class-incremental learning (CIL) is a representative CL setting, where each task involves new categories, and the updated model is required to recognize all learned classes without a given task boundary. Recent CIL approaches typically integrate learnable modules into a pretrained backbone for each task, while freezing existing parameters to avoid catastrophic forgetting of prior knowledge. However, due to the unavailability of data from other tasks for learning the current task, these task-specific modules always fail to distinguish in-task (IT) data (belonging to the associated task) from out-of-task (OOT) data (originating from other tasks) in the inference stage. In this work, motivated by the latest discovery that the visual similarity among OOT samples is significantly higher than that between OOT and IT samples, we propose a CIL framework that leverages vision-language models via a test-time calibration strategy. Specifically, we introduce separate OOT and IT calibration modules, each maintaining a task-specific cache that stores visual features and logits of selected OOT and IT samples. 
Given a test image, its raw logits are first calibrated by the OOT module to suppress overconfident predictions, and then processed by the IT module to reinforce confident ones. This two-stage calibration widens the confidence margin between the ground-truth class (within the correct IT task) and competing classes (from OOT tasks), thereby facilitating the retrieval of the optimal task-specific adapter. Extensive studies on multiple benchmarks of class-incremental learning demonstrate the superiority of the proposed method. 
\end{abstract}

\begin{links}
    \link{Code}{https://github.com/z1968357787/TTCCL}
\end{links}

\begin{figure}[!tb]
  \centering
  \includegraphics[width=1\linewidth]{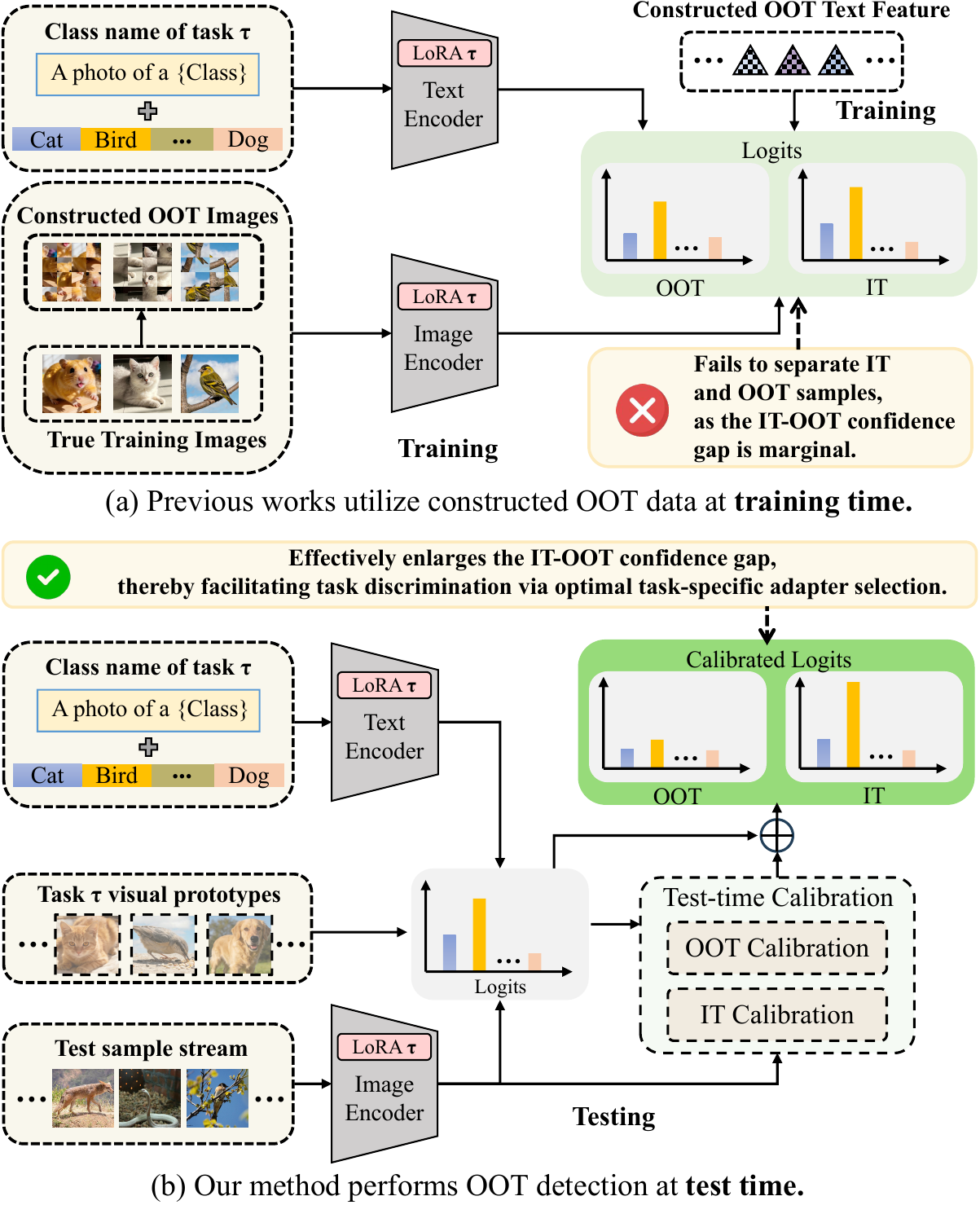}
  \caption{Comparison of OOD-based continual learning methods. (a) Existing methods rely on pseudo-OOT text features or images constructed from in-task (IT) data, which fail to capture real OOT diversity and lead to a narrow confidence gap between IT and OOT predictions. (b) Our method uses real (unlabeled) test-time images to construct IT and OOT samples for logit calibration to widen confidence gaps.
  }
  \label{fig:example}
\end{figure}

\section{Introduction}

Deep neural networks (DNNs) have achieved tremendous success in applications of computer vision~\cite{eccv4,iccv2015girshick,eccv1,image_recognition1}.
However, directly fine-tuning DNNs pre-trained on other tasks for a new task may overwrite parameters associated with old tasks, resulting in the so-called \emph{catastrophic forgetting} of prior knowledge. 
Continual learning (CL) is proposed to tackle this issue. 
Notably, class-incremental learning (CIL) is a representative and challenging CL setting \cite{reg_ewc}, as the model updated on the current task is required to recognize all classes encountered across previous and current tasks, without knowing task identity during inference.

Traditional CIL approaches typically alleviate catastrophic forgetting through parameter regularization \cite{reg_spw,reg_ewc_plus}, sample replay \cite{replay1,icarl}, or model expansion \cite{expansion1,dynaer}. Recent approaches leverage pretrained vision models (e.g., ViT~\cite{vit}) or vision-language models (e.g., CLIP~\cite{clip}) to mitigate catastrophic forgetting. 
These approaches often insert lightweight task-specific modules into a frozen backbone, such as prompts~\cite{coda_prompt,dual_prompt} or adapters~\cite{lae,ease}, for efficient adaptation to new tasks and preservation of knowledge of old tasks.
Then, during inference, two main strategies are adopted to process the outputs of task-specific modules. 
One strategy aggregates the outputs through weighted summation or concatenation~\cite{coda_prompt,moecil}. Although this strategy can integrate cross-task features, the information extracted from different tasks contains task-specific discrepancies, and aggregation may introduce task-irrelevant noise, leading to representational confusion.  
The other strategy selects the correct task-specific module for each test sample~\cite{lang_cl,fine_cl}. This strategy enables independent optimization of task-specific modules and preserves task-specific discriminative features. However, it is hard for task-specific modules to distinguish out-of-task (OOT) samples (originating from other tasks) from in-task (IT) samples (belonging to the adapter-associated task) during inference.

A natural approach to improving task-selection accuracy is to enhance the out-of-distribution (OOD) detection capability~\cite{OOD4CIL} of each task-specific module.
Following this direction, Lang-CL~\cite{lang_cl} and Fine-CL~\cite{fine_cl} construct pseudo-OOD text features and pseudo-OOD images with CLIP to improve the OOD detection capability of each task-specific module. Nevertheless, these pseudo-features are derived from in-task feature distributions and have limited capacity to represent the diverse nature of out-of-task data. 
In this study, we aim to enhance the OOT-detection ability of the CIL model and propose a test-time calibration strategy for CLIP-based continual learning inspired by the observation from a recent OOD-detection study~\cite{dcac}, i.e., 
given the identical predicted class, any two OOT samples share higher visual similarity than an OOT sample paired with an IT sample assigned this same prediction.
In the CIL setting, unlabeled streaming test images from other tasks can be regarded as high-quality OOT samples for the current task-specific adapter.

Based on this observation, we propose novel OOT and IT calibration modules for the CLIP-based CIL model. During inference, the per-task OOT calibration module maintains an OOT cache, and the per-task IT calibration module maintains an IT cache to collect visual features and predicted logits from unlabeled test images for each task-specific adapter.
Given a test image, the OOT module suppresses overconfident predictions for potential OOT samples, while the IT module further strengthens confident predictions for potential IT samples.
This two-stage calibration process amplifies the \textcolor{black}{confidence gap between the logits of the ground-truth class in the IT task and those of other classes in OOT tasks (denoted as IT-OOT confidence gap)}, thereby facilitating accurate selection of the optimal task-specific adapter.
Figure~\ref{fig:example} shows the comparison of our method with existing methods.
The main contributions are summarized below.

\begin{itemize}
    \item For the first time, a test-time calibration strategy for CIL is proposed, which utilizes an unlabeled test data stream to select the optimal task-specific module for CIL. 
    \item An OOT and an IT calibration module are designed to effectively adjust the predicted logits of test images, thus improving the ability of OOT detection and IT classification for vision-language-based task-specific adapters. 
    \item Extensive experiments on multiple benchmarks demonstrate that our method achieves SOTA CIL performance.
\end{itemize}

\begin{figure*}
  \centering
  \includegraphics[width=1\linewidth]{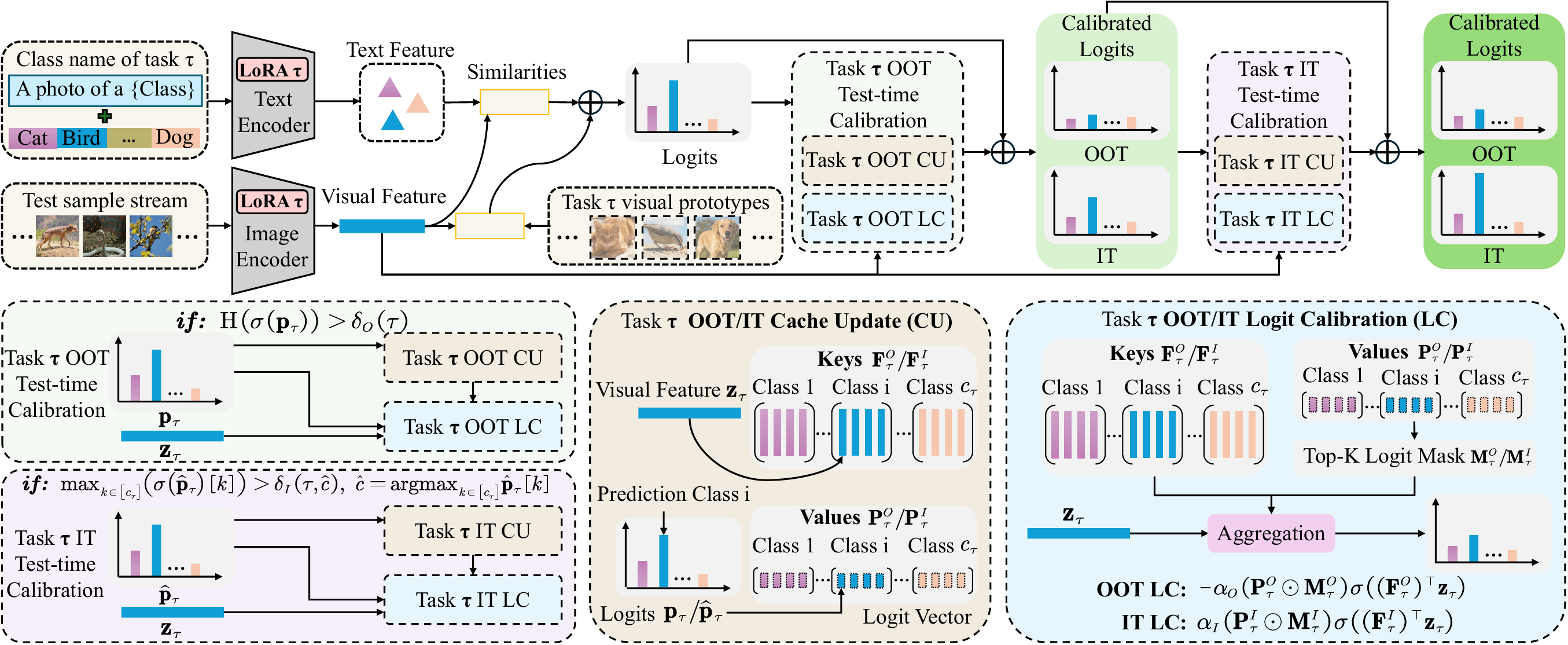}
  \caption{Framework of the proposed method. After training on the $t$-th task, each test image is first passed through the task-$\tau$ adapter (where $\tau \in [t]$) to produce output logits. The original logits are then sequentially processed by the OOT and IT calibration modules, where the OOT (IT) module maintains a cache to collect features as Keys and logits as Values of test images with high entropy (with high predicted probability).   
  }
  \label{fig:framework}
\end{figure*}

\section{Related Work}

We introduce only the most relevant studies of recent CIL approaches here. More details about traditional CIL methods are deferred to Sect~\ref{section:additional_related_works} in the supplementary materials.

\noindent \textbf{CIL with Pretrained Models.} 
These approaches primarily freeze the backbone of a pretrained model and employ parameter-efficient fine-tuning (PEFT) strategies~\cite{lora,peft} to acquire new knowledge for each incoming task. There are two main groups of PEFT methods: prompt tuning~\cite{GaoCC24,coda_prompt,dual_prompt,l2p} and adapter tuning~\cite{moecil,proof,lang_cl,fine_cl}. 
\textit{Prompt tuning-based} methods allocate an independent set of trainable prompt vectors for each task. During inference, the most suitable prompt is selected for a test image via key-value matching mechanisms~\cite{dual_prompt,l2p}.
\textit{Adapter tuning-based} methods incorporate a lightweight, learnable adapter for each task to capture task-specific knowledge, and freeze the parameters of old-task adapters to prevent knowledge forgetting. During inference, for each test image, outputs of different task-specific adapters are aggregated~\cite{moecil,proof} or are dynamically selected for the final prediction~\cite{lang_cl,fine_cl}. Our method falls into the second group and, for the first time, proposes to select the optimal task-specific adapters via a test-time calibration strategy.

\noindent \textbf{OOT Detection-based CIL.} 
Recent studies~\cite{hiland,acl,lang_cl,fine_cl} have explored out-of-task (OOT) detection to facilitate continual learning.
HILAND~\cite{hiland} and ACL~\cite{acl} leverage samples from previous tasks as OOT data to train task-specific classifiers/adapters. 
However, both methods rely on samples from previous tasks as OOT data, which may provide limited coverage of real-world OOT distributions.
In contrast, the vision-language model-based methods, Lang-CL~\cite{lang_cl} and Fine-CL~\cite{fine_cl}, construct pseudo-OOT text features and pseudo-OOT images to enhance the OOT-detection ability of task-specific adapters. Nevertheless, these pseudo-features or pseudo-images are generated from IT data distributions that cannot adequately model the distribution of real OOT data. 
Different from the above approaches, our method employs the unlabeled test images as OOT samples to calibrate models' output logits, widening the IT-OOT confidence gap. This facilitates the precise selection of the task-specific module, improving classification performance during inference.

\section{Methodology}
Class-incremental learning requires a model to sequentially learn disjoint sets of new classes. Specifically, when task $t$ arrives, the model learns $c_t$ new classes from the training dataset $\mathcal{D}_t = \{ (\mathbf{x}_{t,i}, y_{t,i}) \}_{i=1}^{N_{t}}$, where $y_{t,i} \in \mathcal{Y}_t$ is the class label of image $\mathbf{x}_{t,i}$, and $N_{t}$ is the number of training samples in task $t$. Here, $\mathcal{Y}_t$ with cardinality $\lvert\mathcal{Y}_t\rvert = c_{t}$ represents the set of labels for task $t$, and label sets for different tasks are mutually exclusive, i.e., $\mathcal{Y}_t\cap \mathcal{Y}_{t'}=\varnothing$ for $t \ne t'$. During inference, the trained model is required to recognize test images from any of the $C_t = \sum_{\tau=1}^{t}c_{\tau}$ classes seen so far. For simplicity, we denote $[t]=\{1,2,\cdots,t\}$, and denote $\mathbf{x}[k]$ as the $k$-th component ($k\in [d]$) of a vector $\mathbf{x} \in \mathbb{R}^{d}$.

\subsection{Overview}
The proposed test-time calibration framework is illustrated in Figure~\ref{fig:framework}.  
After the model is updated on task $t$ and then deployed for inference, each test image is first processed by the image encoder equipped with the task-$\tau$ adapter ($\tau \in [t]$) to obtain its visual feature vector. The visual feature vector is then aligned with the class text features and visual prototypes of task-$\tau$, respectively. The image-text similarity scores and the image-prototype similarity scores are summed to obtain the initial logits, which are subsequently refined through a \textbf{test-time logit calibration} procedure. 
The test-time logit calibration consists of two sequential modules: an \textbf{OOT calibration module} and an \textbf{IT calibration module}, both of which maintain a cache for each task $\tau$ ($\tau \in [t]$) to store visual features and predicted logits of unlabeled test images. In more detail, the OOT cache collects visual features and original logits of the test images whose predicted probability distribution has a high entropy. These cached features are then used to \textbf{calibrate the overconfident predicted logits} of a test image. Then, the IT cache stores visual features and the calibrated logits (which are the outputs of the OOT module) of the test images whose maximum probability is high. These cached features in the IT module are finally employed to \textbf{enhance the confident predicted logits} of a test image. After the two-stage calibration process, the IT-OOT confidence gap is widened, facilitating robust task discrimination via the optimal task-specific adapter selection.

\subsection{Task-specific Adapter Training}
CLIP exhibits strong representation and zero-shot recognition abilities. However, a non-negligible domain gap typically exists between its pretraining tasks and downstream tasks. Consequently, task-specific adaptation is required to better capture discriminative knowledge of new tasks. However, directly fine-tuning CLIP risks overwriting its valuable pretrained parameters. To address this issue, parameter-efficient fine-tuning is adopted to refine both the image and text encoders while preserving the prior learned knowledge.

Specifically, suppose that the image encoder consists of $L$ transformer layers. When task $t$ arrives, $L$ pairs of newly introduced LoRA adapters are inserted as visual adapters into the Key and Value projection branches of the self-attention blocks in each transformer layer. Each LoRA adapter is composed of two linear layers. The same LoRA insertion strategy is applied to all transformer layers of the text encoder.

For task $t$, the text prompts of all $c_t$ classes, denoted as $\{\mathbf{w}_{t,k}\}^{c_t}_{k=1}$, are constructed using the template “a photo of \{class\}”. All text prompts and all training samples $\mathcal{D}_t$ are used to train the LoRA visual adapters in the image encoder $f^{vis}_{t}$ and the LoRA text adapters in the text encoder $f^{text}_{t}$, with the pre-trained CLIP backbone frozen. Notice that these training data for task $t$ would not be passed through the LoRA adapters of any previous tasks. Optimization is performed via a contrastive learning loss:
\begin{equation} \label{eq:loss}
\begin{aligned}
\mathcal{L}_c=-\frac{1}{|\mathcal D_t|}\sum_{i=1}^{|\mathcal D_t|}\sum_{k=1}^{c_t}\mathbb{I}(y_{t,i}=k)\log\frac{s_{i,k}}{\sum_{j=1}^{c_t}s_{i,j}},
\end{aligned}
\end{equation}
where $s_{i,j}=\exp\!\left(\cos\!\left(f_t^{vis}(\mathbf{x}_{t,i}),f_t^{text}(\mathbf{w}_{t,j})\right)\right)$ and $\cos(\cdot,\cdot)$ denotes the cosine similarity. After learning the $c_t$ new classes in task $t$, the visual prototype (i.e. the class feature centroid) of the $k$-th class ($k \in [c_t]$) is computed as $\mathbf{g}_{t ,k}=\frac{1}{\left| \mathcal{I}_{t ,k} \right|}\sum_{i\in \mathcal{I}_{t ,k}}{f^{vis}_{t}\left( \mathbf{x}_{t ,i} \right)}$, where $\mathcal{I}_{t ,k}$ denotes the index set of images belonging to the $k$-th class of task $t$. After training on task $t$, the updated model needs to recognize test images from all $C_t$ learned classes. Specifically, the score/logit that represents the likelihood of a test image $\mathbf{x}$ belonging to the $k$-th class of task $\tau$ ($\tau \in [t]$) is estimated as:
\begin{equation} \label{eq:logit1}
\small
{p}_{\tau ,k}(\mathbf{x}) =\cos \big( f^{vis}_{\tau}\left( \mathbf{x} \right) ,f_{\tau}^{text}\left( \mathbf{w}_{\tau ,k} \right) \big) + \lambda\cos \big( f^{vis}_{\tau}\left( \mathbf{x} \right) ,\mathbf{g}_{\tau ,k} \big),
\end{equation}
where $\lambda$ is a coefficient to balance the contributions of image-text and image-prototype similarities. We omit $\mathbf{x}$ and write  ${p}_{\tau ,k} = {p}_{\tau ,k}(\mathbf{x})$ when clear from context, and denote the logit vector as $\mathbf{p}_{\tau}=\left[ p_{\tau ,1},p_{\tau ,2},...,p_{\tau ,c_{\tau}} \right]^{\top} \in \mathbb{R}^{c_{\tau}}$. Let $\sigma$ denote the $\operatorname{softmax}$ operator, then $\sigma(\mathbf{p}_{\tau})$ is a probability vector.

\subsection{Test-Time Calibration}
\label{sec:method}
Ideally, given a test image, the initial probabilities generated by the model equipped with the task-$\tau$ adapter differ depending on whether the image is IT or OOT with respect to (w.r.t.) task $\tau$. If the test image is OOT for task $\tau$, the predicted probabilities over the classes of task $\tau$ are expected to be uniformly distributed. In contrast, if the test image is IT for task $\tau$, the predicted probability for the ground-truth class within task $\tau$ is typically significantly higher, whereas those of the remaining classes are substantially lower. However, in real-world scenarios, since the adapter for task $\tau$ has no access to data from other tasks, non-task-$\tau$ samples tend to produce overconfident predictions for certain classes of task $\tau$ (e.g., the classes visually similar to the ground-truth class of the input image). This issue hinders the updated model's ability to distinguish IT from OOT samples, particularly when relying solely on raw logits to output probabilities. Therefore, an OOT and an IT calibration module are introduced to calibrate initial logits and widen the IT-OOT confidence gap.

\noindent \textbf{OOT Test-Time Calibration.} 
During testing, the OOT calibration module assigns an OOT cache for each task to collect potential OOT samples. In the OOT cache for task-$\tau$ with $c_\tau$ classes, a collection of empty feature sets $\left\{ {\mathcal{F}}_{\tau,k}^{O} \right\} _{k=1}^{c_{\tau}}$ and a collection of empty logit sets $\left\{ {\mathcal{P}}_{\tau,k}^{O} \right\} _{k=1}^{c_{\tau}}$ are initialized to store potential OOT visual features and logits separately, with each set ${\mathcal{F}}_{\tau,k}^{O}$ and ${\mathcal{P}}_{\tau,k}^{O}$ used for class $k \in [c_{\tau}]$. This design balances the number of stored samples across classes, thereby ensuring equitable contributions of these classes for the subsequent calibration. Ideally, the predicted probabilities over the classes of task $\tau$ are expected to be uniformly low and approximately evenly distributed when the test image is an OOT sample w.r.t. task $\tau$. Therefore, a test image $\mathbf{x}$ would be identified as a potential OOT sample if the entropy of its predicted probabilities (which are obtained by normalizing the original logits with the softmax operation $\sigma$) exceeds a predefined threshold $\delta_{O}(\tau)$ estimated during training. Specifically, all training images in the $\tau$-th task are passed through the CLIP model with the task-$\tau$ adapter to get predicted probabilities and the corresponding entropy, and the $\beta_{O}$-th percentile (in ascending order) of the entropy of all training images in this task is used as the threshold $\delta_{O}(\tau)$ in the OOT cache. In our experiments, we set $\beta_{O}=95$ to collect features and logits of potential OOT test images.

During testing, a single test sample may be treated as an OOT sample under multiple task adapters. When a high-entropy OOT test sample is identified, i.e., $\text{H}\left( \sigma(\mathbf{p}_{\tau}) \right) >\delta_{O}\left( \tau \right) $,
its visual feature vector $\mathbf{z}_{\tau}=f_{\tau}^{vis}(\mathbf{x})$ and the output logit vector $\mathbf{p}_{\tau}$ are stored in the OOT cache sets ${\mathcal{F}}_{\tau,c}^{O} $ and ${\mathcal{P}}_{\tau,c}^{O} $ of its predicted class ${c}=\text{arg}\max_{k\in [c_{\tau}]} \mathbf{{p}}_{\tau}[k]$, respectively. A first-in-first-out (FIFO) strategy is adopted for updating each set in the OOT cache. When a set reaches its capacity, the oldest sample within it is discarded to make room for the new incoming sample. This dynamic update mechanism enables the OOT cache to capture recent OOT distribution patterns and to adapt efficiently to evolving tasks, providing up-to-date information for subsequent logit calibration.

After a test image is passed through the model and the OOT caches are updated, its original logits would be calibrated by the OOT calibration module. We construct the key matrix $\mathbf{F}_{\tau}^{O}\in \mathbb{R}^{d\times N^{O}_{\tau}}$ by stacking all feature vectors contained in $\left\{\mathcal{F}_{\tau,k}^{O} \right\}_{k=1}^{c_{\tau}}$ and construct the value matrix $\mathbf{P}_{\tau}^{O}\in \mathbb{R}^{c_{\tau}\times N^{O}_{\tau}}$ by stacking all logit vectors contained in $\left\{ {\mathcal{P}}_{\tau,k}^{O} \right\} _{k=1}^{c_{\tau}}$. Here, $N^{O}_{\tau}$ is the number of samples stored in the OOT cache of task $\tau$, and $d$ is the visual feature dimension. Then, based on $\mathbf{F}_{\tau}^{O}$ and $\mathbf{P}_{\tau}^{O}$, a two-layer transformation module is constructed. Specifically, the first projection layer uses $\mathbf{F}_{\tau}^{O}$ as its weight matrix to compute the visual similarity between the test visual feature and the potential OOT features stored in the cache. The second projection layer uses $\mathbf{P}_{\tau}^{O}$ as its weight matrix to aggregate all cached logits, where the similarity scores obtained from the first layer serve as weighting coefficients. The aggregated logits are then added to the original logits to perform calibration. Note that this two-layer transformation module is not learned via training, but is instead dynamically constructed from the potential OOT samples continuously collected in the OOT cache.

To reduce the influence of low-relevance predictions stored in the cache, we apply a sparsification operation to the cached logit matrix $\mathbf{P}_{\tau}^{O}$. Specifically, for each cached logit vector, only the top-$k$ largest values are retained, while all remaining entries are set to zero. To implement this operation, a binary mask matrix $\mathbf{M}_{\tau}^{O} \in \{0,1\}^{c_{\tau}\times N^{O}_{\tau}}$ is constructed to preserve the top-$k$ largest values of each OOT logit vector in $\mathbf{P}_{\tau}^{O}$. The sparsified logit matrix is then obtained as $\mathbf{P}_{\tau}^{O} \odot \mathbf{M}_{\tau}^{O} $, where $\odot$ denotes element-wise matrix multiplication.

The calibrated prediction logits, having the same dimensionality as the original prediction logits, are computed as
\begin{equation} \label{eq:logit_oc}
\mathbf{p}^{O}_{\tau}=-\alpha_{O}( \mathbf{P}_{\tau}^{O}\odot \mathbf{M}_{\tau}^{O}) \sigma \big(( \mathbf{F}_{\tau}^{O})^{\top} \mathbf{z}_{\tau}\big),
\end{equation}
where $\alpha_{O} \in [0,1]$ is a hyperparameter that controls the calibration strength. For a test image $\mathbf{x}$ that is identified as an OOT sample for task $\tau$, its visual feature $\mathbf{z}_{\tau}$ exhibits high visual similarity to the visual features stored in the OOT cache of the same predicted class. As a result, the weighted aggregation $(\mathbf{F}_{\tau}^{O})^{\top} \mathbf{z}_{\tau}$ in Eq.~(\ref{eq:logit_oc}) would produce relatively large score for the predicted class $c = \arg\max_{k\in [c_{\tau}]}\mathbf{p}_{\tau}[k]$. By introducing a negative sign, $\mathbf{p}^{O}_{\tau}$ can effectively suppress the overconfident predictions in the original predicted logit vector $\mathbf{p}_{\tau}$. The calibrated logits are then computed as
\begin{equation} \label{eq:logit_oot}
\mathbf{\hat{p}}_{\tau}=\mathbf{p}_{\tau}+\mathbf{p}^{O}_{\tau}.
\end{equation}
After this calibration, the softmax output (i.e., the prediction probabilities) of the logit vector $\mathbf{\hat{p}_{\tau}}$ of potential OOT samples in task $\tau$ becomes more likely to be uniformly low and approximately evenly distributed.

\noindent \textbf{IT Test-Time Calibration.} 
After the OOT calibration process, for task $\tau$, a collection of feature sets $\left\{ {\mathcal{F}}_{\tau,k}^{I} \right\} _{k=1}^{c_{\tau}}$ and a collection of logit sets $\left\{ {\mathcal{P}}_{\tau,k}^{I} \right\} _{k=1}^{c_{\tau}}$ are utilized to store potential IT visual features and the calibrated logit outputs from the OOT calibration module.
Ideally, given a test image, if it is an IT sample from task $\tau$, the predicted probability of the ground-truth class within task $\tau$ should be large, while the probabilities of remaining classes should be correspondingly low. Based on this assumption, the probability value of the predicted class is used as the criterion for selecting potential IT samples. Specifically, for task $\tau$, if the maximum predicted probability of a test image is associated with class $k$ and exceeds the corresponding predefined threshold $\delta_{I}(\tau,k)$, this image would be identified as a potential IT sample and stored in the set associated with the predicted class $k$ in the IT cache. Note that each threshold $\delta_{I}(\tau,k)$ is estimated in the training phase. Specifically, during training for task $\tau$, all training samples are passed through the CLIP model equipped with the task-$\tau$ adapter to output predicted probabilities, and the maximum predicted probabilities of all training samples are collected. 
The $\beta_{I}$-th percentile (in ascending order) of collected probabilities for class $k$ in task $\tau$ is used as the IT cache threshold $\delta_{I}(\tau,k)$. 
Here, $\beta_{I}$ is set to $95$ to collect potential IT features and logits.

The FIFO update strategy is also adopted to update each feature set and logit set in the IT cache. Specifically, after a test sample $\mathbf{x}$ is processed by the OOT calibration module, it is further processed by the IT calibration module. If its maximum probability $\max_{k\in[c_{\tau}]} \left(\sigma(\mathbf{\hat{p}}_{\tau})[k] \right) >\delta_{I}\left( {\tau},{\hat{c}} \right) $, the visual feature $\mathbf{z}_{\tau}$ and the calibrated logits $\mathbf{\hat{p}}_{\tau}$ would be stored in the feature set ${\mathcal{F}}_{\tau,\hat{c}}^{I} $ and the logit set ${\mathcal{P}}_{\tau,\hat{c}}^{I} $ of IT cache respectively, where $\hat{c}=\text{arg}\max_{k\in [c_{\tau}]} \mathbf{\hat{p}}_{\tau}[k] $ denotes the predicted class.  When the set of the predicted class in the cache reaches its capacity, the oldest sample within it is discarded to make room for the new incoming sample.

After obtaining the OOT-calibrated logits $\mathbf{\hat{p}}_{\tau}$ and the updated IT cache through the above procedure, the stored features/logits in the current IT cache are used to further calibrate the logits of the test sample. We construct the key matrix $\mathbf{F}_{\tau}^{I}\in \mathbb{R}^{d\times N^{I}_{\tau}}$ by stacking all feature vectors contained in $\left\{ {\mathcal{F}}_{\tau,k}^{I} \right\} _{k=1}^{c_{\tau}}$ and construct the value matrix $\mathbf{P}_{\tau}^{I}\in \mathbb{R}^{c_{\tau}\times N^{I}_{\tau}}$ by stacking all logit vectors contained in $\left\{ {\mathcal{P}}_{\tau,k}^{I} \right\} _{k=1}^{c_{\tau}}$. Here, $N^{I}_{\tau}$ denotes the number of samples stored in the IT cache of task $\tau$.
Similarly to the OOT calibration, the prediction logits calibrated by the IT calibration module are computed as
\begin{equation} \label{eq:logit_ic}
\mathbf{p}^{I}_{\tau}=\alpha_{I}\left( \mathbf{P}_{\tau}^{I}\odot \mathbf{M}_{\tau}^{I} \right)\sigma \big( ( \mathbf{F}_{\tau}^{I})^{\top} \mathbf{z}_{\tau} \big) \,,
\end{equation}
where $\alpha_{I} \in [0,1]$ is a hyperparameter controlling the calibration strength, and the binary mask matrix $\mathbf{M}_{\tau}^{I} \in \{0,1\}^{ c_{\tau}\times N^{I}_{\tau}}$ is used to retain the top-$k$ largest values of each IT logit vector in $\mathbf{P}_{\tau}^{I}$ to suppress low-confidence predictions.
For a test image that is identified as an IT sample for task $\tau$, its visual feature $\mathbf{z}_{\tau}$ exhibits high visual similarity to the visual features stored in the IT cache of the same predicted class. As a result, the weighted aggregation $( \mathbf{F}_{\tau}^{I})^{\top} \mathbf{z}_{\tau}$ in Eq.~(\ref{eq:logit_ic}) produces a large score for the category $\arg\max_{k\in [c_{\tau}]} \mathbf{\hat{p}}_{\tau}[k] $ predicted by the calibrated logits.
Adding the term $\mathbf{p}^{I}_{\tau}$ to the calibrated logits $\mathbf{\hat{p}}_{\tau}$ output by the OOT module, the final calibrated logits of the test image are obtained as
\begin{equation} \label{eq:logit_it}
\mathbf{\tilde{p}}_{\tau}=\mathbf{\hat{p}}_{\tau}+\mathbf{p}^{I}_{\tau} \,.
\end{equation}

\subsection{Overall Inference with the Calibrated Logits}
After the two-stage calibration, the confidence gap between the maximum logit $\max_{k\in [c_{\tau}]}\mathbf{\tilde{p}}_{\tau}[k]$ from task $\tau$ (the task identity of test image $\mathbf{x}$) and the maximum logit $\max_{k\in [c_{s}]}\mathbf{\tilde{p}}_{s}[k]$ from all other tasks ($s \neq \tau$) is widened. The calibrated logit vector of a test image over all learned tasks is $\mathbf{\tilde{p}}_{overall} = [\mathbf{\tilde{p}}_{1}^{\top},\mathbf{\tilde{p}}_{2}^{\top},...,\mathbf{\tilde{p}}_{t}^{\top}]^{\top}$. The class label is predicted as $\arg\max_{k \in [C_{t}]}\mathbf{\tilde{p}}_{overall}[k]$. The complete procedure is shown in Algorithm~\ref{alg:calibration} of the supplementary material.

\section{Experiments}
\subsection{Experimental Setup}
\noindent{\textbf{Datasets.}}
Two coarse-grained datasets, CIFAR100 and ImageNet-R, and two fine-grained datasets, CUB200 and Cars196, were used to evaluate the proposed method. Detailed descriptions of these datasets are deferred to Table~\ref{tab:four_datasets} of  Sect~\ref{sec:dataset_details} in the supplementary materials due to space limits.

\noindent{\textbf{Evaluation Metrics.}} 
We adopt ``Last-ACC (L-ACC)'' and ``Avg-ACC (A-ACC)'' as evaluation metrics. Let $a_t$ denote the classification accuracy of the model on the test data for all learned classes after training on task $t$. Then, Last-ACC is defined as $a_T$, and Avg-ACC is defined as $\frac{1}{T}\sum_{t=1}^{T}a_t$.

\begin{table*}[!ht]
    \centering
    \small
    \setlength{\tabcolsep}{5pt}
    \begin{tabular}{lcccccccccccc}
        \toprule
        \multirow{3}{*}{ Method }
        &\multicolumn{4}{c}{{CIFAR100}}
        &\multicolumn{4}{c}{{ImageNet-R}}
        &\multicolumn{2}{c}{{CUB200}}
        &\multicolumn{2}{c}{{Cars196}}\\
        \cmidrule(lr){2-5} \cmidrule(lr){6-9} \cmidrule(lr){10-11} \cmidrule(lr){12-13}
        &\multicolumn{2}{c}{$T$ = 5}&\multicolumn{2}{c}{$T$ = 10}
        &\multicolumn{2}{c}{$T$ = 5}&\multicolumn{2}{c}{$T$ = 10}
        &\multicolumn{2}{c}{$T$ = 10}
        &\multicolumn{2}{c}{$T$ = 10}\\

        \cmidrule(lr){2-3} \cmidrule(lr){4-5}
        \cmidrule(lr){6-7} \cmidrule(lr){8-9}
        \cmidrule(lr){10-11} \cmidrule(lr){12-13}

        & L-ACC & A-ACC & L-ACC & A-ACC
        & L-ACC & A-ACC & L-ACC & A-ACC
        & L-ACC & A-ACC
        & L-ACC & A-ACC\\

        \midrule
        & \multicolumn{12}{c}{{\textit{Memory-required methods}}} \\
        iCaRL
        & 78.47 & 86.30 & 76.37 & 85.63
        & 78.68 & 85.61 & 74.79 & 84.87
        & 63.01 & 79.25
        & 58.77 & 81.09 \\
        DarkER++
        & 71.70 & 82.90 & 69.02 & 82.53
        & 71.73 & 80.92 & 69.80 & 81.26
        & 44.31 & 67.70
        & 45.07 & 71.93 \\
        PROOF
        & 76.88 & 83.59 & 76.34 & 84.70
        & 77.51 & 82.69 & 77.78 & 83.75
        & 71.37 & 81.34
        & 75.26 & 86.23 \\
        \midrule
        & \multicolumn{12}{c}{{\textit{Memory-free methods}}} \\
        ZS-CLIP
        & 65.43 & 75.09 & 65.43 & 76.59
        & 72.80 & 78.50 & 72.80 & 79.34
        & 48.53 & 61.86
        & 59.54 & 72.28 \\
        L2P
        & 76.13 & 84.16 & 73.01 & 82.17
        & 75.55 & 82.32 & 72.86 & 81.10
        & 63.05 & 74.89
        & 69.36 & 81.73 \\
        Dual-P
        & 77.07 & 85.31 & 74.12 & 82.98
        & 76.94 & 83.07 & 73.76 & 82.07
        & 63.09 & 75.20
        & 69.62 & 82.03 \\
        CODA-P
        & 76.37 & 84.65 & 68.76 & 81.19
        & 72.47 & 80.79 & 65.54 & 77.67
        & 59.76 & 72.66
        & 63.68 & 79.32 \\
        MOECIL
        & 78.13 & 85.27 & 76.33 & 84.75
        & 78.68 & 83.61 & 78.54 & 84.15
        & 55.17 & 70.48
        & 69.84 & 83.05 \\
        EASE
        & 80.70 & 87.00 & 77.58 & 85.68
        & 76.72 & 83.77 & 75.38 & 83.71
        & 72.78 & 80.95
        & 78.76 & 86.28 \\
        Lang-CL
        & 83.24 & 89.04 & 81.49 & 88.44
        & 82.46 & 87.14 & 81.77 & 87.15
        & 70.37 & 80.75
        & 77.52 & 87.43 \\
        Fine-CL
        & 84.81 & 90.00 & 82.03 & 89.61
        & 83.38 & 88.81 & 82.69 & 88.53
        & 71.83 & 82.69
        & 79.18 & 88.47 \\
        SD-LoRA
        & 80.65 & 85.60 & 76.31 & 83.37
        & 78.77 & 82.98 & 76.25 & 81.40
        & 63.15 & 77.20
        & 71.09 & 83.46 \\
        MG-CLIP
        & 81.02 & 87.21 & 79.69 & 86.94
        & 80.97 & 84.75 & 80.18 & 85.18
        & 65.95 & 75.94
        & 74.03 & 83.28 \\
        Engine
        & 78.42 & 84.47 & 76.51 & 84.81
        & 78.81 & 85.75 & 78.19 & 84.64
        & 75.01 & 83.18
        & 80.23 & 87.15 \\
        LfI
        & 82.10 & 86.84 & 80.47 & 87.30
        & 81.10 & 85.37 & 80.03 & 85.84
        & 73.14 & 82.38
        & 78.49 & 87.32 \\

        \midrule
        \rowcolor{gray!30}
        \textbf{Ours}
        & \textbf{86.98} & \textbf{91.63} & \textbf{85.16} & \textbf{91.03}
        & \textbf{84.99} & \textbf{89.12} & \textbf{83.87} & \textbf{89.06}
        & \textbf{75.84} & \textbf{84.26}
        & \textbf{82.55} & \textbf{89.82} \\

        \bottomrule
    \end{tabular}
    \caption{Class-incremental learning performance of different methods on four datasets under three random seeds. CIFAR100 and ImageNet-R report results for $T$=5 and $T$=10 tasks; CUB200 and Cars196 only report results for $T$=10 tasks. Results for other task counts and standard deviations are provided in Sect~\ref{sec:full_results} of the supplementary materials.}
    \label{tab:four_datasets_cil}
\end{table*}

\begin{figure}[!h]
    \centering
    \includegraphics[width=1\linewidth]{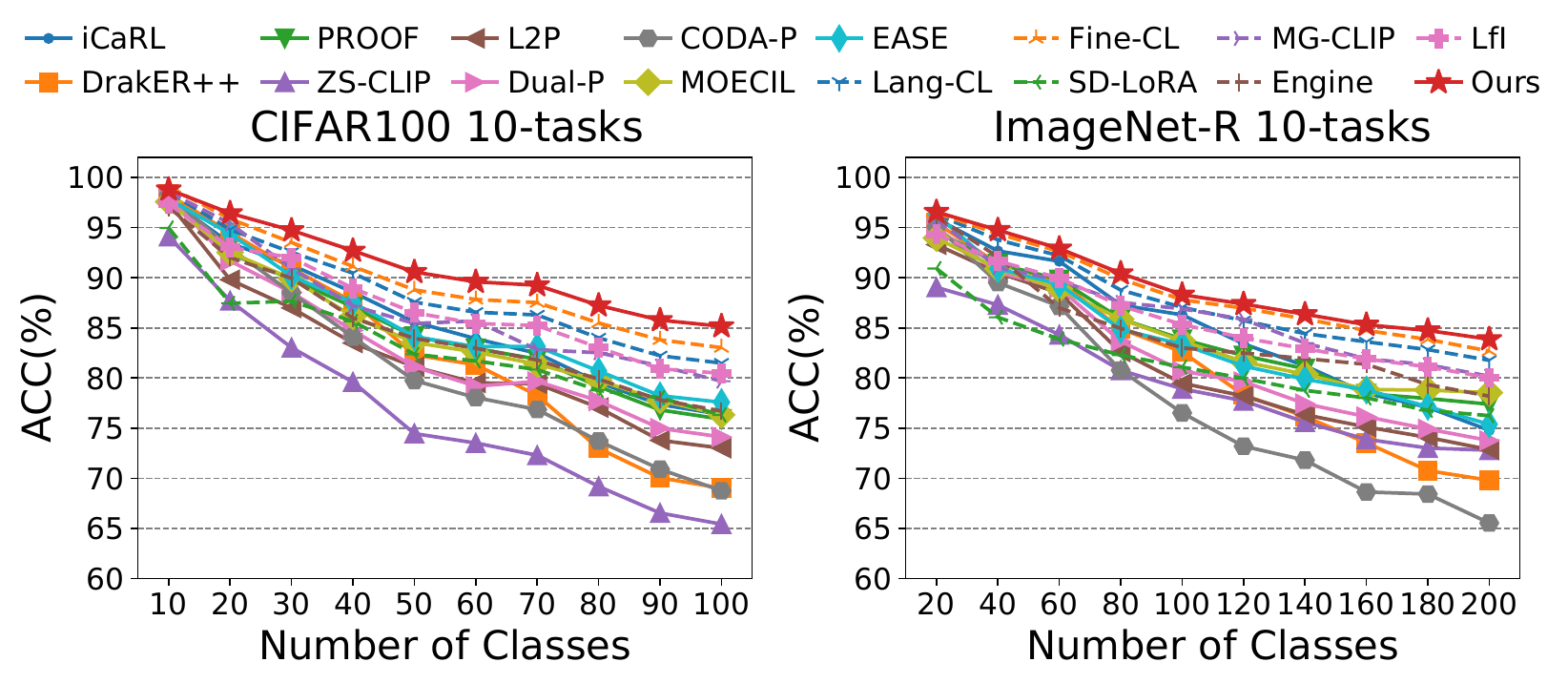}
    \caption{Comparison of class-incremental learning methods on CIFAR100 and ImageNet-R (10-task).}
    \label{fig:performance}
\end{figure}

\begin{table}[!t]
\centering
\small
\setlength{\tabcolsep}{4pt}
\begin{tabular}{ccc|cccc}
\toprule
\multirow{2}{*}{\textbf{Adapter}} &
\multirow{2}{*}{\textbf{OC}} &
\multirow{2}{*}{\textbf{IC}} &
\multicolumn{2}{c}{\textbf{CIFAR100}} &
\multicolumn{2}{c}{\textbf{ImageNet-R}} \\
\cmidrule(lr){4-5} \cmidrule(lr){6-7}
 &  &  & L-ACC & A-ACC & L-ACC & A-ACC \\
\midrule
-- & -- & -- & 65.43 & 76.59 & 72.80 & 79.34 \\
Shared & -- & -- & 70.06 & 81.87 & 76.87 & 83.69 \\
Specific & -- & -- & 81.25 & 88.68 & 81.17 & 87.64 \\
Specific & $\checkmark$ & -- & 83.97 & 90.61 & 82.87 & 88.28 \\
Specific & -- & $\checkmark$ & 82.99 & 89.66 & 82.65 & 88.23 \\

\midrule
\rowcolor{gray!30}
Specific & $\checkmark$ & $\checkmark$ &
\textbf{85.16} & \textbf{91.03} & \textbf{83.87} & \textbf{89.06} \\

\bottomrule
\end{tabular}
\caption{Ablation study on CIFAR100 and ImageNet-R (10-task).
\textbf{OC}/\textbf{IC}: OOT/IT Test-time Calibration.
\textbf{Shared}: task-shared adapters.
\textbf{Specific}: task-specific adapters.}
\label{tab:ablation1}
\end{table}

\begin{figure*}[!htb]
    \centering
    \includegraphics[width=1\linewidth]{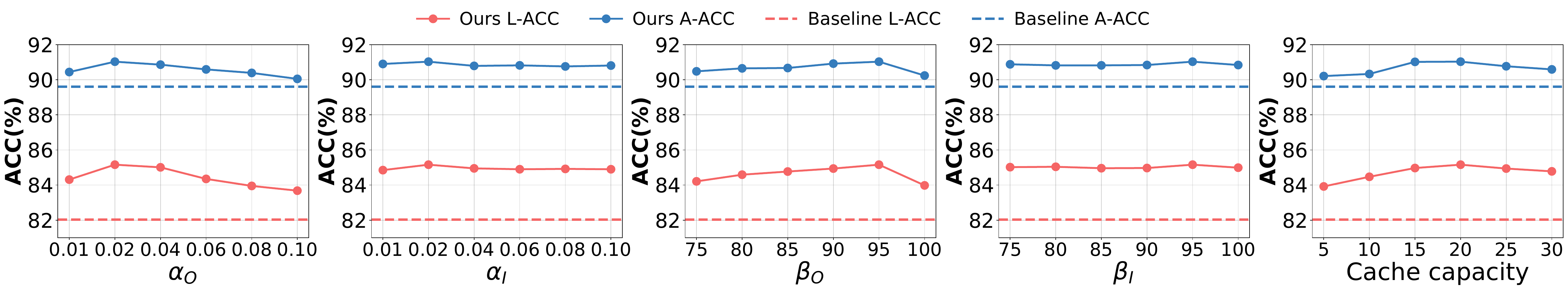}
    \caption{Sensitivity study of hyperparameters.}
    \label{fig:sensitivity_main}

\end{figure*}

\noindent{\textbf{Baselines and Implementation Details.}}
We compared the proposed method with both memory-required methods which store a small subset of training data from previous tasks, including iCaRL~\cite{icarl}, DarkER++~\cite{darker}, and PROOF~\cite{proof}, as well as memory-free methods, including ZS-CLIP~\cite{zs_clip}, L2P~\cite{l2p}, Dual-P~\cite{dual_prompt}, CODA-P~\cite{coda_prompt}, MOECIL~\cite{moecil}, EASE~\cite{ease}, Lang-CL~\cite{lang_cl}, Fine-CL~\cite{fine_cl}, MG-CLIP~\cite{mg_clip}, SD-LoRA~\cite{sd_lora}, Engine~\cite{engine}, and LfI~\cite{lfi}. For memory-required methods, the maximum memory size was set to 2,000 samples for CIFAR100, 4,000 for ImageNet-R, and 400 for both CUB200 and Cars196. More implementation details are provided in Sect~\ref{sec:implementation_details} and~\ref{sec:baseline_details} of the supplementary materials.

\subsection{Efficacy Evaluation}
Our method outperforms all strong baselines on both coarse-grained datasets and fine-grained datasets (Table~\ref{tab:four_datasets_cil}). For example, under the 10-task setting (i.e., the number $T$ of tasks is 10), our method outperforms Fine-CL by 3.13\% in Last-ACC on CIFAR100. 
Figure~\ref{fig:performance} confirms that our method degrades more slowly than all baselines. Similar findings are obtained across the four datasets with different task counts, as reported in Tables~\ref{tab:cifar100-imagenet-r}-\ref{tab:cub200-cars196} and Figure~\ref{fig:benchmark_all} in supplementary Sect~\ref{sec:full_results}.  

\subsection{Ablation Study}
Table~\ref{tab:ablation1} presents the effectiveness of each component of our method. Rows~1 and~2 show that adapter-based fine-tuning for each task enables rapid adaptation to new knowledge. Comparing Rows 2 and 3 reveals that task-specific adapters enable independent optimization, thereby mitigating forgetting of old knowledge. Furthermore, comparisons between Rows~3 and~4 and between Rows~3 and~5 demonstrate that applying OOT and IT calibrations to task-specific logits enlarges the IT-OOT confidence gap to enable more accurate selection of task-specific adapters. Finally, comparing Row~6 with Rows~4 and~5 shows that combining both calibration modules further enhances CIL performance. More ablation studies are provided in supplementary Sect.~\ref{sec:additional_ablation_study}.

\subsection{Sensitivity Study}
Hyperparameter sensitivity was evaluated under the CIFAR100 10-task setting. Hyperparameters include the calibration strengths $\alpha_{O}$ and $\alpha_{I}$, the quantile thresholds $\beta_{O}$ and $\beta_{I}$, and the cache capacity per task for each class. The results are shown in Figure~\ref{fig:sensitivity_main}. 
As all hyperparameters vary within reasonable ranges, our method's Last-ACC and Avg-ACC fluctuate by at most 1.48\% and 0.98\%, respectively, while consistently outperforming the strongest baseline, Fine-CL. These results demonstrate the robustness of our method to hyperparameter choices. Additional hyperparameter sensitivity experiments are provided in supplementary Sect~\ref{sec:sensitivity}.

\subsection{Generalizability Study}

\noindent{\textbf{Alternative VLM Backbone.}}
To evaluate the generalizability of our method across pretrained VLM backbones, the default pretrained CLIP backbone was replaced with OpenCLIP for both our method and all representative baselines. As shown in Table~\ref{tab:openclip_performance}, our method consistently outperforms all baselines with the OpenCLIP backbone, demonstrating its generalizability across different pretrained VLM backbones.






\begin{table}[!t]
\centering
\small
\setlength{\tabcolsep}{4pt}
\begin{tabular}{l|cccc}
\toprule
\multirow{2}{*}{\textbf{Method}}  & \multicolumn{2}{c}{\textbf{CIFAR100}} & \multicolumn{2}{c}{\textbf{ImageNet-R}} \\
\cmidrule(lr){2-3} \cmidrule(lr){4-5}
 & L-ACC & A-ACC & L-ACC & A-ACC \\
\midrule
ZS-CLIP  & 80.01\scriptsize{$\pm$0.12} & 86.92\scriptsize{$\pm$0.23} & 82.93\scriptsize{$\pm$0.07} & 87.71\scriptsize{$\pm$0.18} \\
PROOF  & 84.18\scriptsize{$\pm$0.21} & 90.56\scriptsize{$\pm$0.15} & 83.53\scriptsize{$\pm$0.26} & 89.08\scriptsize{$\pm$0.03} \\
Lang-CL & 81.54\scriptsize{$\pm$0.17} & 88.98\scriptsize{$\pm$0.10} & 84.11\scriptsize{$\pm$0.22} & 89.49\scriptsize{$\pm$0.04} \\

Fine-CL & 86.50\scriptsize{$\pm$0.06} & 92.08\scriptsize{$\pm$0.20} & 86.90\scriptsize{$\pm$0.29} & 91.00\scriptsize{$\pm$0.01} \\
Engine & 79.22\scriptsize{$\pm$0.14} & 86.92\scriptsize{$\pm$0.27} & 80.37\scriptsize{$\pm$0.05} & 86.22\scriptsize{$\pm$0.19} \\
LfI & 82.57\scriptsize{$\pm$0.31} & 87.72\scriptsize{$\pm$0.75} & 84.25\scriptsize{$\pm$0.14} & 84.49\scriptsize{$\pm$0.92} \\

\midrule
\rowcolor{gray!30}
Ours & \textbf{87.63\scriptsize{$\pm$0.25}} & \textbf{92.48\scriptsize{$\pm$0.02}} & \textbf{87.30\scriptsize{$\pm$0.21}} & \textbf{91.76\scriptsize{$\pm$0.11}} \\

\bottomrule
\end{tabular}
\caption{CIL performance with OpenCLIP as the backbone on CIFAR100 and ImageNet-R under the 10-task setting.}
\label{tab:openclip_performance}
\end{table}

\noindent{\textbf{Compatibility with Existing Baselines.}}
The proposed test-time calibration module can be integrated with existing CIL methods that perform task-specific adapter selection during inference, such as Lang-CL and Fine-CL. As shown in Table~\ref{tab:compatibility}, incorporating the calibration module into existing methods consistently improves their CIL performance. For example, on CIFAR100, the calibration module improves Lang-CL by 3.16\% and 2.17\% in Last-ACC and Avg-ACC, respectively. This validates the applicability of the calibration module to adapter-tuning-based CIL methods.





\begin{table}[!t]
\centering
\small
\setlength{\tabcolsep}{4pt}
\begin{tabular}{l|cccc}
\toprule
\multirow{2}{*}{\textbf{Method}}  & \multicolumn{2}{c}{\textbf{CIFAR100}} & \multicolumn{2}{c}{\textbf{ImageNet-R}} \\
\cmidrule(lr){2-3} \cmidrule(lr){4-5}
 & L-ACC & A-ACC & L-ACC & A-ACC \\
\midrule

Lang-CL & 81.49\scriptsize{$\pm$0.15} & 88.44\scriptsize{$\pm$0.20} & 81.77\scriptsize{$\pm$0.12} & 87.15\scriptsize{$\pm$0.29} \\
\rowcolor{gray!30}
w/Ours & \textbf{84.65\scriptsize{$\pm$0.52}} & \textbf{90.61\scriptsize{$\pm$0.52}} & \textbf{82.59\scriptsize{$\pm$0.39}} & \textbf{88.53\scriptsize{$\pm$0.33}} \\

\midrule
Fine-CL & 82.03\scriptsize{$\pm$0.46} & 89.61\scriptsize{$\pm$0.29} & 82.69\scriptsize{$\pm$0.52} & 88.53\scriptsize{$\pm$0.30} \\
\rowcolor{gray!30}
w/Ours & \textbf{84.55\scriptsize{$\pm$0.16}} & \textbf{90.94\scriptsize{$\pm$0.12}} & \textbf{84.20\scriptsize{$\pm$0.27}} & \textbf{89.46\scriptsize{$\pm$0.19}} \\

\bottomrule
\end{tabular}
\caption{CIL performance yielded by combining our calibration modules with other adapter-tuning methods on CIFAR100 and ImageNet-R under the 10-task setting.}
\label{tab:compatibility}
\end{table}





\begin{table}[!bt]
\centering
\small
\setlength{\tabcolsep}{3pt}
\begin{tabular}{l|cccccc}
\toprule
\multirow{2}{*}{\textbf{Method}}  & \multicolumn{2}{c}{\textbf{1-shot}} & \multicolumn{2}{c}{\textbf{4-shot}} & \multicolumn{2}{c}{\textbf{16-shot}}  \\
\cmidrule(lr){2-3} \cmidrule(lr){4-5} \cmidrule(lr){6-7}
 & L-ACC & A-ACC & L-ACC & A-ACC & L-ACC & A-ACC\\
\midrule
MOECIL  & 65.71 & 76.49 & 66.01 & 76.59 & 66.89 & 77.11 \\
EASE  & 28.48 & 38.36 & 50.11 & 59.68 & 61.54 & 68.19 \\
Lang-CL & 67.13 & 78.21 & 69.11 & 79.92 & 72.37 & 82.02 \\

Fine-CL & 67.98 & 78.56 & 69.08 & 79.17 & 72.87 & 82.15 \\
Engine & 62.86 & 72.83 & 64.33 & 74.98 & 65.56 & 75.97 \\

\midrule
\rowcolor{gray!30}
Ours & \textbf{71.44} & \textbf{80.82} & \textbf{72.65} & \textbf{81.85} & \textbf{74.71} & \textbf{83.16} \\

\bottomrule
\end{tabular}
\caption{Few-shot CIL performance of different methods on CIFAR100 under the 10-task setting.}
\label{tab:few-shot}
\end{table}

\noindent{\textbf{Few-Shot Class-Incremental Learning.}}
Table~\ref{tab:few-shot} shows that the proposed method maintains strong CIL performance in few-shot scenarios.  
Under the representative CIFAR100 10-task setting, the number of training images per class in each task is set to 1, 4, and 16, respectively. In all settings, our method consistently outperforms the baselines. 

\color{black}
\section{Conclusion}

Leveraging a vision-language model, we propose a CIL framework for adapter-tuning methods by incorporating a novel test-time calibration strategy. The framework integrates dedicated OOT and IT calibration modules, each maintaining a per-task cache to store the visual features and logits from the stream of unlabeled test images. The initial predicted logits of a test image are first calibrated by the OOT modules to lower overconfident predictions, and then calibrated by the IT modules to enhance confident predictions, thus widening the IT-OOT confidence gap for effective adapter selection. Extensive experiments on multiple benchmarks of CIL further demonstrate the superiority of the proposed method. 

\section*{Acknowledgments}
This work is supported in part by the National Natural Science Foundation of China (Grant Nos. 62571559 and 62506394), the Major Key Project of PCL (Grant No. PCL2026A01-2), the Guangdong Excellent Youth Team Program (Grant No. 2023B1515040025), and the Guangdong Basic and Applied Basic Research Foundation (Grant No. 2026A1515010200).

\bibliography{aaai2027}


\clearpage
\appendix
\section*{\huge Supplementary Material}
\setcounter{secnumdepth}{2}

\setcounter{page}{1}
\setcounter{table}{5}
\setcounter{figure}{4}
\section{Additional Related Works}
\renewcommand\thesubsection{A.\arabic{subsection}}
\label{section:additional_related_works}

\noindent \textbf{Traditional Class Incremental Learning.} 
Traditional class-incremental learning approaches can be broadly categorized into three groups.
\textit{Regularization-based} methods~\cite{reg_spw,reg_ewc,reg_ewc_plus} mitigate catastrophic forgetting by constraining updates to parameters that are important for previous tasks. However, as the number of tasks increases, the accumulation of regularization constraints significantly restricts the model’s capacity to learn new knowledge.
\textit{Replay-based} methods~\cite{replay2,darker,replay1,icarl} alleviate forgetting by jointly training the model on a small set of stored representative samples from previous tasks and data from the current task. Nevertheless, limited memory budgets often result in class imbalance between old and new tasks, preventing the model from effectively preserving prior knowledge.
\textit{Model expansion-based} methods~\cite{expansion1,expansion2,expansion3,dynaer} introduce additional task-specific parameters for each new task while freezing previously learned parameters to retain old knowledge. However, this strategy inevitably leads to excessive model growth, and selecting the appropriate task-specific module during inference remains challenging.


\begin{table}[ht]
    \caption{Statistics of four datasets. 
    `$[s_{\text{min}}, s_{\text{max}}]$': the range of image width and height for corresponding dataset. }
    \centering
    \resizebox{1\linewidth}{!}{
    \begin{tabular}{lcccccc}
        \toprule
        
        \multicolumn{1}{l}{Dataset }  &\multicolumn{1}{c}{{Classes}}&\multicolumn{1}{c}{{Train set}}&\multicolumn{1}{c}{{Test set}}&\multicolumn{1}{c}{{Number of tasks}}&\multicolumn{1}{c}{{Size}}   \\

        \midrule

        CIFAR100 & 100 & 50,000& 10,000  &5, 10, 20 & 32 $\times$ 32\\
        ImageNet-R & 200 & 24,000& 6,000  &5, 10, 20 & [19, 7016]\\
        CUB200 & 200 &  5,994&  5,794&5, 10, 20 & [120, 500]\\
        Cars196 & 196 &  8,144&  8,041&5, 10, 20 & [41, 7800]\\
    
        \bottomrule
    \end{tabular}}
    
    \label{tab:four_datasets}

\end{table}

\section{Dataset Details}
\renewcommand\thesubsection{B.\arabic{subsection}}
\label{sec:dataset_details}
In this paper, the CIFAR100~\cite{cifar100}, ImageNet-R~\cite{imagenet_r}, CUB200~\cite{cub200}, and Cars196~\cite{cars196} datasets are used as benchmarks to evaluate the performance of our method in class-incremental learning. The statistics of these datasets are summarized in Table~\ref{tab:four_datasets}, and detailed descriptions are provided below.
\begin{enumerate}
    \item {\textbf{CIFAR100}} is a widely used benchmark dataset consisting of 60,000 RGB color images with a resolution of $32\times32$ pixels. It contains 50,000 training images and 10,000 testing images distributed over 100 classes. These classes cover diverse categories such as everyday objects, animals, plants, and scenes, making CIFAR100 a standard benchmark for evaluating image classification algorithms in machine learning and computer vision.
    \item {\textbf{ImageNet-R}} (ImageNet-Renditions) is a derivative dataset designed to evaluate model robustness. It contains approximately 30,000 images spanning 200 ImageNet classes, where images are presented in non-photographic artistic styles such as sketches, cartoons, paintings, sculptures, graffiti, embroidery, and game artwork. Due to its significant distribution shift from natural images, it is commonly used to assess generalization ability under out-of-distribution and stylized visual conditions.
    \item {\textbf{CUB200}} is a fine-grained image recognition benchmark containing 200 bird species with 11,788 images. The dataset provides rich annotations and subtle inter-class visual differences, making it particularly suitable for evaluating a model’s capability to distinguish highly similar categories in fine-grained classification tasks.
    \item {\textbf{Cars196}} is a fine-grained image classification dataset comprising 16,185 color images across 196 car categories, which differ in brand, model, and production year. The dataset is split into 8,144 training images and 8,041 testing images. It is widely used to evaluate fine-grained recognition performance, especially in scenarios requiring discrimination of visually similar vehicle models.
\end{enumerate}

\section{Implementation Details}
\renewcommand\thesubsection{C.\arabic{subsection}}
\label{sec:implementation_details}
All experiments were conducted using OpenAI’s pretrained CLIP~\cite{clip} with ViT-B/16 as the backbone. During training, the AdamW optimizer with cosine annealing and a learning rate of 0.005 was used to fine-tune the task-specific adapters in the image encoder and the text encoder. The hidden dimension of each task-specific adapter (LoRA rank) was set to 24, and the coefficient $\lambda$ was set to $1$. The training and testing batch sizes were set to 64, and each task was trained for 30 epochs. At test time, $\alpha_{O}$ and $\alpha_{I}$ were set to 0.02, and top-$k$ values for mask matrices $\mathbf{M}_{\tau}^{O}$ and $\mathbf{M}_{\tau}^{I}$ were set to 2. The capacities of the OOT cache and IT cache of each task were both set to 20 samples per class. The percentile thresholds $\beta_{O}$ and $\beta_{I}$ were set to 95. All images were resized to $224 \times 224$ pixels. All experiments were conducted using three different random seeds. Different random seeds resulted in different sample orders in the test stream. The class order was randomly shuffled using a fixed seed (1993). Caches are reset at each incremental stage, and test stream is processed only once, reflecting realistic test-time deployment.

\section{Baseline Details}
\renewcommand\thesubsection{D.\arabic{subsection}}
\label{sec:baseline_details}
Numerous baselines are employed to compare with our method in terms of class-incremental learning performance. The descriptions of these methods are provided below.
\begin{enumerate}
    \item \textbf{iCaRL~\cite{icarl} and DarkER++~\cite{darker}:} Both methods belong to the \textit{replay-based} approaches. Specifically, \textbf{iCaRL} adopts a herding sampling strategy to store representative samples from previous tasks, which are then jointly used with new-task data to train the updated model. In contrast, \textbf{DarkER++} employs a reservoir sampling strategy to retain previous-task samples along with the corresponding output logits from previous task models, enabling knowledge distillation between old and new models during continual learning.
    \item \textbf{L2P~\cite{l2p}, Dual-P~\cite{dual_prompt}, and CODA-P~\cite{coda_prompt}:} These methods introduce \textit{learnable prompts} into a \textit{single-modal pretrained backbone} to facilitate task-specific learning. \textbf{L2P} constructs a learnable key-value prompt pool with a similarity-based query mechanism that dynamically selects appropriate prompts for each task. \textbf{Dual-P}, an extension of L2P, further incorporates G-Prompt to capture task-agnostic knowledge and E-Prompt to model task-specific knowledge within a frozen pretrained backbone. \textbf{CODA-P} employs an attention-based mechanism to compose prompts and introduces an orthogonality constraint to mitigate interference between previously acquired knowledge and newly learned information.
    \item \textbf{EASE~\cite{ease} and SD-LoRA~\cite{sd_lora}:} Both methods fall into the category of \textit{single-modal pretrained model–based} approaches and adopt \textit{adapter-based} fine-tuning. \textbf{EASE} trains a lightweight adapter module for each new task to construct task-specific subspaces. These adapters span high-dimensional feature spaces, enabling joint decision-making across multiple subspaces. \textbf{SD-LoRA}, in contrast, continuously disentangles the learning of magnitude and direction in task-specific LoRA modules while keeping the directions learned from previous tasks fixed. During inference, it dynamically adjusts the contribution of each direction based on the learned magnitudes, thereby balancing knowledge across tasks and mitigating catastrophic forgetting.
    \item \textbf{ZS-CLIP~\cite{zs_clip}:} This method leverages the strong \textit{zero-shot} capability of \textit{pretrained CLIP} for continual learning. It performs continual classification without any fine-tuning or adaptation by directly aligning visual features with the text features of class names.
    \item \textbf{PROOF~\cite{proof}, MOECIL~\cite{moecil}, MG-CLIP~\cite{mg_clip}, Engine~\cite{engine}, and LfI~\cite{lfi}:} These five methods are \textit{CLIP-based} continual learning approaches. \textbf{PROOF} inserts task-specific learnable adapters at the end of both the image encoder and text encoder to acquire new task knowledge while freezing previously learned adapters to preserve prior knowledge, and additionally introduces a learnable context prompt to enhance cross-modal alignment. \textbf{MOECIL} learns a set of routers and expert adapters for each task and further trains a Distribution Discriminative Auto-Selector that automatically chooses appropriate routers during inference based on the input image distribution. \textbf{MG-CLIP} maintains the original modality gap between CLIP’s visual and textual representations during continual learning to preserve pretrained knowledge and reduce forgetting; it also introduces a classifier in the visual feature space to compensate for limitations caused by the modality gap and improve adaptation to new data. \textbf{Engine} adopts task-specific adapter fine-tuning at the end of the image encoder and text encoder and leverages GPT-4~\cite{gpt4} to generate distinctive visual attribute descriptions for each class, which are injected into the model to facilitate knowledge transfer. It mitigates forgetting by generating pseudo visual prototypes for joint training of task-specific adapters and employs a coarse-to-fine classification strategy during inference. \textbf{LfI} mines CLIP’s internal knowledge without external models: it generates self-supervised pseudo-captions to bridge the text distribution gap and applies adaptive mutual distillation to fuse complementary vision-text strengths, retaining vanilla CLIP architecture at inference.
    \item \textbf{Lang-CL~\cite{proof} and Fine-CL~\cite{fine_cl}:} Both methods build upon \textbf{CLIP} by inserting \textit{task-specific LoRA} modules into the image encoder for each task and leverage \textit{OOD detection} mechanisms to facilitate the selection of appropriate task-specific LoRA modules in continual learning. Specifically, \textbf{Lang-CL} utilizes ChatGPT~\cite{chatgpt} to generate multiple textual descriptions for each class and constructs OOD text features from these descriptions, which are encouraged to diverge from visual features during training, thereby enhancing the OOD detection capability of the task-specific LoRA modules. \textbf{Fine-CL}, in addition to introducing task-specific visual adapters into the image encoder, inserts task-shared LoRA modules on the text side. It also adopts a Jigsaw-based strategy to construct pseudo-OOD images, which are jointly trained with real images to improve the OOD detection ability of the task-specific visual adapters.
\end{enumerate}

\begin{table*}[!ht]
    \centering
    
    \resizebox{1\linewidth}{!}{
    \begin{tabular}{lcccccccccccc}
        \toprule
        \multirow{3}{*}{ Method }  &\multicolumn{6}{c}{{CIFAR100}} &\multicolumn{6}{c}{{ImageNet-R}}\\
       \cmidrule(lr){2-7} \cmidrule(lr){8-13}
         &\multicolumn{2}{c}{{$T$ = 5}}&\multicolumn{2}{c}{{$T$ = 10}} &\multicolumn{2}{c}{{$T$ = 20}}   &\multicolumn{2}{c}{{$T$ = 5}} &\multicolumn{2}{c}{{$T$ = 10}} &\multicolumn{2}{c}{{$T$ =20}}  \\
        
        \cmidrule(lr){2-3} \cmidrule(lr){4-5} \cmidrule(lr){6-7} \cmidrule(lr){8-9} \cmidrule(lr){10-11} \cmidrule(lr){12-13}
        
       & L-ACC & A-ACC & L-ACC & A-ACC & L-ACC & A-ACC & L-ACC & A-ACC &  L-ACC & A-ACC & L-ACC & A-ACC\\ 
        
        \midrule
        & \multicolumn{12}{c}{{\textit{Memory-required methods}}} \\
        iCaRL & 78.47\scriptsize{$\pm$1.05} & 86.30\scriptsize{$\pm$0.89} & 76.37\scriptsize{$\pm$1.06} & 85.63\scriptsize{$\pm$0.89} & 74.68\scriptsize{$\pm$0.72} & 85.04\scriptsize{$\pm$0.43} & 78.68\scriptsize{$\pm$0.13} & 85.61\scriptsize{$\pm$0.42} & 74.79\scriptsize{$\pm$0.28} & 84.87\scriptsize{$\pm$0.18} & 70.76\scriptsize{$\pm$0.45} & 83.12\scriptsize{$\pm$0.21} \\
        DarkER++ &  71.70\scriptsize{$\pm$2.07} & 82.90\scriptsize{$\pm$1.47} & 69.02\scriptsize{$\pm$0.55} & 82.53\scriptsize{$\pm$0.05} & 68.63\scriptsize{$\pm$1.01} & 83.29\scriptsize{$\pm$0.18} & 71.73\scriptsize{$\pm$1.17} & 80.92\scriptsize{$\pm$0.38} & 69.80\scriptsize{$\pm$0.76} & 81.26\scriptsize{$\pm$0.24} & 67.88\scriptsize{$\pm$0.53} & 80.35\scriptsize{$\pm$0.31} \\
        PROOF & 76.88\scriptsize{$\pm$0.23} & 83.59\scriptsize{$\pm$0.05} & 76.34\scriptsize{$\pm$0.38} & 84.70\scriptsize{$\pm$0.08} & 74.31\scriptsize{$\pm$0.92} & 84.26\scriptsize{$\pm$0.39} & 77.51\scriptsize{$\pm$0.41} & 82.69\scriptsize{$\pm$0.04} & 77.78\scriptsize{$\pm$0.39} & 83.75\scriptsize{$\pm$0.08} & 76.38\scriptsize{$\pm$1.48} & 83.62\scriptsize{$\pm$0.67} \\
        \midrule 
        & \multicolumn{12}{c}{{\textit{Memory-free methods}}} \\
        ZS-CLIP   & 65.43 & 75.09 & 65.43 & 76.59 & 65.43 & 77.36 & 72.80 & 78.50 & 72.80 & 79.34 & 72.80 & 80.02 \\
        L2P & 76.13\scriptsize{$\pm$0.03} & 84.16\scriptsize{$\pm$0.17} & 73.01\scriptsize{$\pm$0.12} & 82.17\scriptsize{$\pm$0.11} & 68.03\scriptsize{$\pm$0.30} & 79.60\scriptsize{$\pm$0.18} & 75.55\scriptsize{$\pm$0.11} & 82.32\scriptsize{$\pm$0.09} & 72.86\scriptsize{$\pm$0.28} & 81.10\scriptsize{$\pm$0.25} & 67.94\scriptsize{$\pm$0.19} & 78.28\scriptsize{$\pm$0.20} \\
        Dual-P &  77.07\scriptsize{$\pm$0.44} & 85.31\scriptsize{$\pm$0.17} & 74.12\scriptsize{$\pm$0.15} & 82.98\scriptsize{$\pm$0.08} & 69.66\scriptsize{$\pm$0.73} & 80.28\scriptsize{$\pm$0.32} & 76.94\scriptsize{$\pm$0.31} & 83.07\scriptsize{$\pm$0.02} & 73.76\scriptsize{$\pm$0.14} & 82.07\scriptsize{$\pm$0.03} & 69.30\scriptsize{$\pm$0.30} & 78.86\scriptsize{$\pm$0.49} \\
        CODA-P  &  76.37\scriptsize{$\pm$0.59} & 84.65\scriptsize{$\pm$0.06} & 68.76\scriptsize{$\pm$0.21} & 81.19\scriptsize{$\pm$0.36} & 56.21\scriptsize{$\pm$2.41} & 74.65\scriptsize{$\pm$0.55} & 72.47\scriptsize{$\pm$0.33} & 80.79\scriptsize{$\pm$0.09} & 65.54\scriptsize{$\pm$0.66} & 77.67\scriptsize{$\pm$0.26} & 62.62\scriptsize{$\pm$0.83} & 76.43\scriptsize{$\pm$0.25} \\
        MOECIL  &  78.13\scriptsize{$\pm$0.70} & 85.27\scriptsize{$\pm$0.16} & 76.33\scriptsize{$\pm$0.37} & 84.75\scriptsize{$\pm$0.28} & 75.27\scriptsize{$\pm$0.52} & 84.34\scriptsize{$\pm$0.30} & 78.68\scriptsize{$\pm$0.38} & 83.61\scriptsize{$\pm$0.21} & 78.54\scriptsize{$\pm$0.35} & 84.15\scriptsize{$\pm$0.15} & 77.95\scriptsize{$\pm$0.31} & 83.78\scriptsize{$\pm$0.04} \\
        EASE  & 80.70\scriptsize{$\pm$0.18} & 87.00\scriptsize{$\pm$0.09} & 77.58\scriptsize{$\pm$0.02} & 85.68\scriptsize{$\pm$0.15} & 73.95\scriptsize{$\pm$0.12} & 84.09\scriptsize{$\pm$0.06} & 76.72\scriptsize{$\pm$0.12} & 83.77\scriptsize{$\pm$0.06} & 75.38\scriptsize{$\pm$0.17} & 83.71\scriptsize{$\pm$0.13} & 73.68\scriptsize{$\pm$0.18} & 82.15\scriptsize{$\pm$0.04} \\
        Lang-CL  & 83.24\scriptsize{$\pm$0.17} & 89.04\scriptsize{$\pm$0.11} & 81.49\scriptsize{$\pm$0.15} & 88.44\scriptsize{$\pm$0.20} & 77.26\scriptsize{$\pm$0.59} & 86.40\scriptsize{$\pm$0.07} & 82.46\scriptsize{$\pm$0.31} & 87.14\scriptsize{$\pm$0.42} & 81.77\scriptsize{$\pm$0.12} & 87.15\scriptsize{$\pm$0.29} & 79.32\scriptsize{$\pm$0.23} & 86.77\scriptsize{$\pm$0.23} \\
        Fine-CL & 84.81\scriptsize{$\pm$0.15} & 90.00\scriptsize{$\pm$0.14} & 82.03\scriptsize{$\pm$0.46} & 89.61\scriptsize{$\pm$0.29} & 78.30\scriptsize{$\pm$0.15} & 87.68\scriptsize{$\pm$0.16} & 83.38\scriptsize{$\pm$0.21} & 88.81\scriptsize{$\pm$0.16} & 82.69\scriptsize{$\pm$0.52} & 88.53\scriptsize{$\pm$0.30} & 80.19\scriptsize{$\pm$0.17} & 87.03\scriptsize{$\pm$0.25} \\

        SD-LoRA & 80.65\scriptsize{$\pm$1.09} & 85.60\scriptsize{$\pm$0.98} & 76.31\scriptsize{$\pm$1.64} & 83.37\scriptsize{$\pm$0.46} & 75.72\scriptsize{$\pm$2.39} & 83.94\scriptsize{$\pm$1.22} & 78.77\scriptsize{$\pm$0.36} & 82.98\scriptsize{$\pm$1.32} & 76.25\scriptsize{$\pm$1.23} & 81.40\scriptsize{$\pm$1.53} & 74.03\scriptsize{$\pm$0.07} & 79.88\scriptsize{$\pm$0.71} \\

        MG-CLIP & 81.02\scriptsize{$\pm$0.52} & 87.21\scriptsize{$\pm$0.09} & 79.69\scriptsize{$\pm$0.36} & 86.94\scriptsize{$\pm$0.04} & 78.18\scriptsize{$\pm$0.59} & 85.67\scriptsize{$\pm$0.06} & 80.97\scriptsize{$\pm$0.25} & 84.75\scriptsize{$\pm$0.06} & 80.18\scriptsize{$\pm$0.31} & 85.18\scriptsize{$\pm$0.09} & 77.40\scriptsize{$\pm$0.15} & 84.24\scriptsize{$\pm$0.16} \\
        Engine  &  78.42\scriptsize{$\pm$0.38} & 84.47\scriptsize{$\pm$0.04} & 76.51\scriptsize{$\pm$0.35} & 84.81\scriptsize{$\pm$0.19} & 74.87\scriptsize{$\pm$0.37} & 83.50\scriptsize{$\pm$0.10} & 78.81\scriptsize{$\pm$0.18} & 85.75\scriptsize{$\pm$0.18} & 78.19\scriptsize{$\pm$0.14} & 84.64\scriptsize{$\pm$0.12} & 76.43\scriptsize{$\pm$0.25} & 82.93\scriptsize{$\pm$0.38} \\
        LfI & 82.10\scriptsize{$\pm$0.71} & 86.84\scriptsize{$\pm$0.24} & 80.47\scriptsize{$\pm$0.33} & 87.30\scriptsize{$\pm$0.07} & 77.33\scriptsize{$\pm$0.53} & 86.36\scriptsize{$\pm$0.27} & 81.10\scriptsize{$\pm$0.58} & 85.37\scriptsize{$\pm$0.16} & 80.03\scriptsize{$\pm$0.41} & 85.84\scriptsize{$\pm$0.24} & 78.04\scriptsize{$\pm$0.90} & 84.84\scriptsize{$\pm$0.12} \\
        
        \midrule

        \rowcolor{gray!30}
        \textbf{Ours} & \textbf{86.98\scriptsize{$\pm$0.14}} & \textbf{91.63\scriptsize{$\pm$0.04}} & \textbf{85.16\scriptsize{$\pm$0.12}} & \textbf{91.03\scriptsize{$\pm$0.16}} & \textbf{79.89\scriptsize{$\pm$0.15}} & \textbf{88.14\scriptsize{$\pm$0.30}} & \textbf{84.99\scriptsize{$\pm$0.14}} & \textbf{89.12\scriptsize{$\pm$0.02}} & \textbf{83.87\scriptsize{$\pm$0.29}} & \textbf{89.06\scriptsize{$\pm$0.15}} & \textbf{81.23\scriptsize{$\pm$0.09}} & \textbf{87.99\scriptsize{$\pm$0.20}} \\

        \bottomrule
    \end{tabular}}
    \caption{Class-incremental learning performance of different methods on CIFAR100 and ImageNet-R with different numbers of tasks (i.e., $T$=5, 10, 20), respectively.}
    \label{tab:cifar100-imagenet-r}
\end{table*}

\begin{table*}[!ht]
    \centering
    
    \resizebox{1\linewidth}{!}{
    \begin{tabular}{lcccccccccccc}
        \toprule
        \multirow{3}{*}{ Method }  &\multicolumn{6}{c}{{CUB200}} &\multicolumn{6}{c}{{Cars196}}\\
       \cmidrule(lr){2-7} \cmidrule(lr){8-13}
         &\multicolumn{2}{c}{{$T$ = 5}}&\multicolumn{2}{c}{{$T$ = 10}} &\multicolumn{2}{c}{{$T$ = 20}}   &\multicolumn{2}{c}{{$T$ = 5}} &\multicolumn{2}{c}{{$T$ = 10}} &\multicolumn{2}{c}{{$T$ =20}}  \\
        
        \cmidrule(lr){2-3} \cmidrule(lr){4-5} \cmidrule(lr){6-7} \cmidrule(lr){8-9} \cmidrule(lr){10-11} \cmidrule(lr){12-13}
        
       & L-ACC & A-ACC & L-ACC & A-ACC & L-ACC & A-ACC & L-ACC & A-ACC &  L-ACC & A-ACC & L-ACC & A-ACC\\ 
        
        \midrule
        & \multicolumn{12}{c}{{\textit{Memory-required methods}}} \\
        iCaRL & 69.54\scriptsize{$\pm$0.39} & 81.08\scriptsize{$\pm$0.15} & 63.01\scriptsize{$\pm$0.65} & 79.25\scriptsize{$\pm$0.25} & 58.05\scriptsize{$\pm$1.02} & 77.04\scriptsize{$\pm$0.54} & 67.52\scriptsize{$\pm$0.80} & 84.40\scriptsize{$\pm$0.17} & 58.77\scriptsize{$\pm$0.48} & 81.09\scriptsize{$\pm$0.16} & 52.23\scriptsize{$\pm$1.08} & 77.79\scriptsize{$\pm$0.09} \\
        DarkER++  & 54.38\scriptsize{$\pm$0.67} & 72.10\scriptsize{$\pm$0.46} & 44.31\scriptsize{$\pm$1.37} & 67.70\scriptsize{$\pm$0.77} & 38.00\scriptsize{$\pm$0.44} & 61.68\scriptsize{$\pm$1.07} & 56.34\scriptsize{$\pm$0.44} & 77.32\scriptsize{$\pm$0.49} & 45.07\scriptsize{$\pm$0.85} & 71.93\scriptsize{$\pm$0.31} & 33.91\scriptsize{$\pm$1.77} & 65.21\scriptsize{$\pm$0.16} \\
        PROOF  & 71.07\scriptsize{$\pm$0.28} & 80.64\scriptsize{$\pm$0.13} & 71.37\scriptsize{$\pm$0.24} & 81.34\scriptsize{$\pm$0.07} & 70.60\scriptsize{$\pm$0.29} & 81.50\scriptsize{$\pm$0.07} & 74.69\scriptsize{$\pm$0.41} & 85.58\scriptsize{$\pm$0.02} & 75.26\scriptsize{$\pm$0.15} & 86.23\scriptsize{$\pm$0.13} & 75.63\scriptsize{$\pm$0.83} & 86.27\scriptsize{$\pm$0.21} \\
        \midrule
        & \multicolumn{12}{c}{{\textit{Memory-free methods}}} \\
        ZS-CLIP  & 48.53 & 59.89 & 48.53 & 61.86 & 48.53 & 63.04 & 59.54 & 70.36 & 59.54 & 72.28 & 59.54 & 72.92 \\
        L2P  & 68.59\scriptsize{$\pm$0.26} & 78.57\scriptsize{$\pm$0.26} & 63.05\scriptsize{$\pm$0.41} & 74.89\scriptsize{$\pm$0.11} & 53.71\scriptsize{$\pm$0.59} & 67.90\scriptsize{$\pm$0.58} & 74.35\scriptsize{$\pm$0.47} & 84.38\scriptsize{$\pm$0.29} & 69.36\scriptsize{$\pm$0.31} & 81.73\scriptsize{$\pm$0.22} & 59.49\scriptsize{$\pm$1.05} & 74.64\scriptsize{$\pm$0.38} \\
        Dual-P  & 68.44\scriptsize{$\pm$0.17} & 78.53\scriptsize{$\pm$0.13} & 63.09\scriptsize{$\pm$0.42} & 75.20\scriptsize{$\pm$0.37} & 55.48\scriptsize{$\pm$0.84} & 69.31\scriptsize{$\pm$0.42} & 75.31\scriptsize{$\pm$0.35} & 85.09\scriptsize{$\pm$0.20} & 69.62\scriptsize{$\pm$0.26} & 82.03\scriptsize{$\pm$0.15} & 60.29\scriptsize{$\pm$0.38} & 75.40\scriptsize{$\pm$0.39} \\
        CODA-P & 66.27\scriptsize{$\pm$0.12} & 76.92\scriptsize{$\pm$0.10} & 59.76\scriptsize{$\pm$0.27} & 72.66\scriptsize{$\pm$0.80} & 53.62\scriptsize{$\pm$1.57} & 68.96\scriptsize{$\pm$0.77} & 72.71\scriptsize{$\pm$1.11} & 83.40\scriptsize{$\pm$0.76} & 63.68\scriptsize{$\pm$0.35} & 79.32\scriptsize{$\pm$0.61} & 58.00\scriptsize{$\pm$0.37} & 74.47\scriptsize{$\pm$0.92} \\
        MOECIL  & 59.08\scriptsize{$\pm$0.56} & 72.05\scriptsize{$\pm$0.37} & 55.17\scriptsize{$\pm$1.57} & 70.48\scriptsize{$\pm$1.05} & 50.77\scriptsize{$\pm$0.02} & 66.26\scriptsize{$\pm$0.92} & 72.31\scriptsize{$\pm$0.35} & 84.20\scriptsize{$\pm$0.16} & 69.84\scriptsize{$\pm$0.47} & 83.05\scriptsize{$\pm$0.18} & 68.29\scriptsize{$\pm$0.72} & 80.55\scriptsize{$\pm$0.38} \\
        EASE  & 74.67\scriptsize{$\pm$0.01} & 82.04\scriptsize{$\pm$0.08} & 72.78\scriptsize{$\pm$0.26} & 80.95\scriptsize{$\pm$0.11} & 70.19\scriptsize{$\pm$0.20} & 79.95\scriptsize{$\pm$0.20} & 79.96\scriptsize{$\pm$0.16} & 86.92\scriptsize{$\pm$0.16} & 78.76\scriptsize{$\pm$0.08} & 86.28\scriptsize{$\pm$0.07} & 76.42\scriptsize{$\pm$0.04} & 84.59\scriptsize{$\pm$0.06} \\
        Lang-CL & 71.83\scriptsize{$\pm$0.27} & 80.82\scriptsize{$\pm$0.28} & 70.37\scriptsize{$\pm$0.66} & 80.75\scriptsize{$\pm$0.37} & 67.35\scriptsize{$\pm$0.99} & 78.20\scriptsize{$\pm$0.75} & 79.54\scriptsize{$\pm$1.18} & 87.97\scriptsize{$\pm$0.68} & 77.52\scriptsize{$\pm$0.54} & 87.43\scriptsize{$\pm$0.30} & 71.89\scriptsize{$\pm$0.65} & 83.38\scriptsize{$\pm$0.53} \\
        Fine-CL & 76.51\scriptsize{$\pm$0.13} & 83.75\scriptsize{$\pm$0.15} & 71.83\scriptsize{$\pm$0.63} & 82.69\scriptsize{$\pm$0.42} & 68.40\scriptsize{$\pm$0.77} & 80.47\scriptsize{$\pm$0.35} & 82.75\scriptsize{$\pm$0.63} & 89.84\scriptsize{$\pm$0.25} & 79.18\scriptsize{$\pm$0.09} & 88.47\scriptsize{$\pm$0.19} & 75.03\scriptsize{$\pm$0.57} & 86.37\scriptsize{$\pm$0.13} \\
        SD-LoRA & 65.62\scriptsize{$\pm$2.33} & 78.06\scriptsize{$\pm$1.33} & 63.15\scriptsize{$\pm$2.76} & 77.20\scriptsize{$\pm$0.73} & 54.27\scriptsize{$\pm$3.96} & 71.67\scriptsize{$\pm$1.10} & 73.09\scriptsize{$\pm$0.16} & 84.64\scriptsize{$\pm$0.12} & 71.09\scriptsize{$\pm$0.16} & 83.46\scriptsize{$\pm$0.26} & 65.03\scriptsize{$\pm$0.06} & 81.42\scriptsize{$\pm$0.09} \\
        MG-CLIP & 69.22\scriptsize{$\pm$0.46} & 78.45\scriptsize{$\pm$0.22} & 65.95\scriptsize{$\pm$0.14} & 75.94\scriptsize{$\pm$0.29} & 63.93\scriptsize{$\pm$0.50} & 73.75\scriptsize{$\pm$0.21} & 77.05\scriptsize{$\pm$0.48} & 85.06\scriptsize{$\pm$0.30} & 74.03\scriptsize{$\pm$0.48} & 83.28\scriptsize{$\pm$0.38} & 71.89\scriptsize{$\pm$0.44} & 81.61\scriptsize{$\pm$0.03} \\
        Engine & 76.41\scriptsize{$\pm$0.08} & 83.87\scriptsize{$\pm$0.03} & 75.01\scriptsize{$\pm$0.11} & 83.18\scriptsize{$\pm$0.11} & 74.21\scriptsize{$\pm$0.19} & 81.25\scriptsize{$\pm$0.22} & 80.89\scriptsize{$\pm$0.14} & 85.91\scriptsize{$\pm$0.05} & 80.23\scriptsize{$\pm$0.11} & 87.15\scriptsize{$\pm$0.07} & 78.41\scriptsize{$\pm$0.20} & 85.30\scriptsize{$\pm$0.05} \\
        LfI & 74.25\scriptsize{$\pm$0.41} & 81.74\scriptsize{$\pm$0.12} & 73.14\scriptsize{$\pm$0.98} & 82.38\scriptsize{$\pm$0.18} & 72.93\scriptsize{$\pm$0.82} & 82.41\scriptsize{$\pm$0.25} & 79.19\scriptsize{$\pm$0.79} & 87.78\scriptsize{$\pm$0.33} & 78.49\scriptsize{$\pm$0.35} & 87.32\scriptsize{$\pm$0.18} & 75.21\scriptsize{$\pm$0.51} & 84.38\scriptsize{$\pm$86.47} \\
        \midrule
        \rowcolor{gray!30}
        \textbf{Ours} & \textbf{77.46\scriptsize{$\pm$0.25}} & \textbf{84.35\scriptsize{$\pm$0.10}} & \textbf{75.84\scriptsize{$\pm$0.06}} & \textbf{84.26\scriptsize{$\pm$0.05}} & \textbf{74.77\scriptsize{$\pm$0.05}} & \textbf{84.33\scriptsize{$\pm$0.21}} & \textbf{84.11\scriptsize{$\pm$0.31}} & \textbf{90.46\scriptsize{$\pm$0.07}} & \textbf{82.55\scriptsize{$\pm$0.26}} & \textbf{89.82\scriptsize{$\pm$0.09}} & \textbf{80.35\scriptsize{$\pm$0.05}} & \textbf{88.89\scriptsize{$\pm$0.27}}\\

        \bottomrule
    \end{tabular}}
    \caption{Class-incremental learning performance of different methods on CUB200 and Cars196 with different numbers of tasks.}
    \label{tab:cub200-cars196}

\end{table*}

\begin{figure*}[!tb]
    \centering
    \includegraphics[width=1\linewidth]{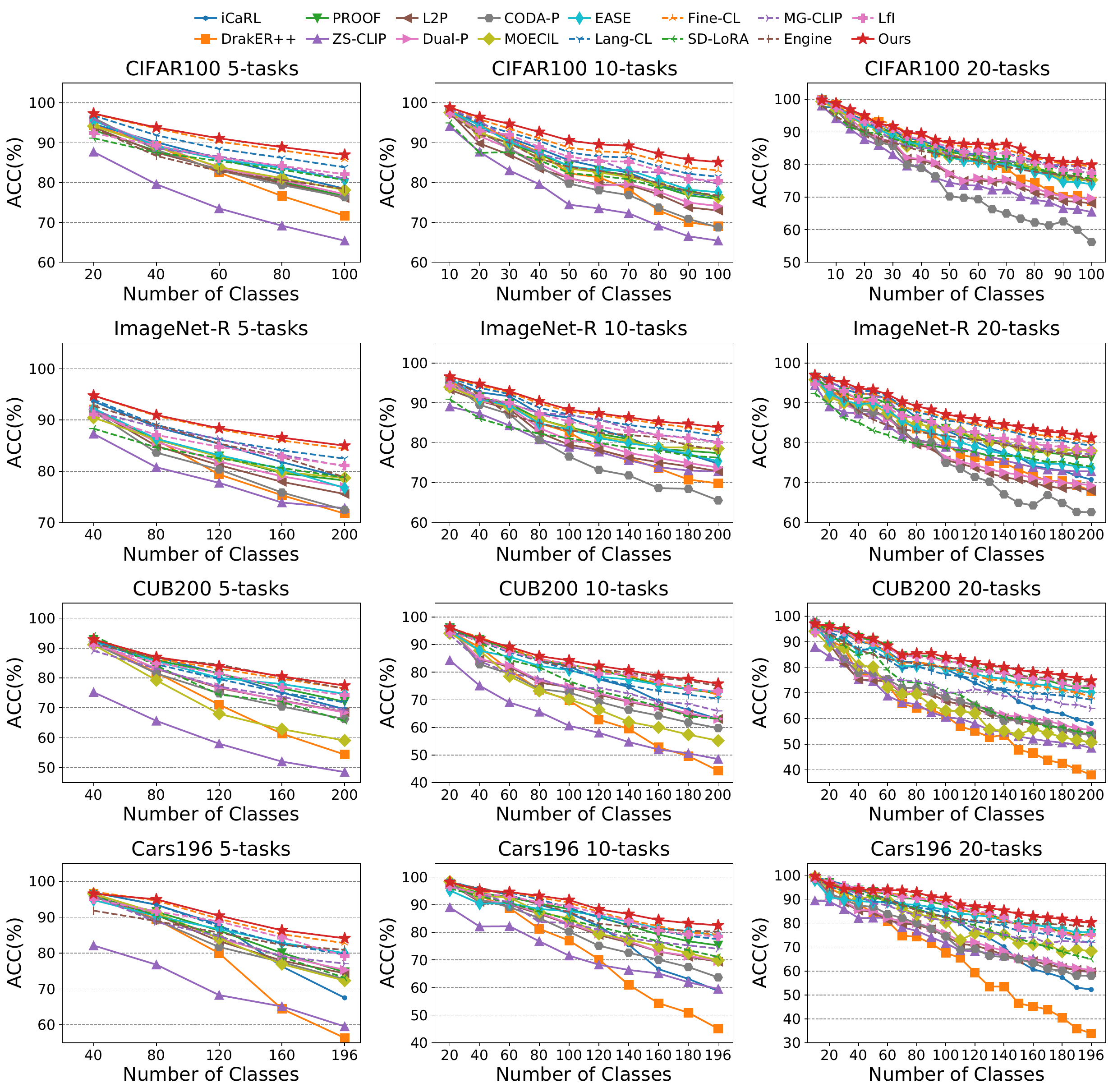}
    \caption{Class-incremental learning performance of different methods on the four datasets with different numbers of tasks (i.e., $T$=5, 10, 20), respectively.}
    \label{fig:benchmark_all}
\end{figure*}

\section{Additional Experimental Results}
\renewcommand\thesubsection{E.\arabic{subsection}}
\subsection{Full Efficacy Evaluation}
\label{sec:full_results}
Tables~\ref{tab:cifar100-imagenet-r} and~\ref{tab:cub200-cars196} present the class-incremental learning performance of our method and baselines on coarse-grained and fine-grained datasets under different numbers of tasks. The results show that as the number of tasks varies within $\{5,10,20\}$, our method consistently outperforms existing baselines across all four datasets. Specifically, on coarse-grained datasets, our method surpasses the strong baseline Fine-CL by more than 1.50\% in Last-ACC across all three task settings on CIFAR100, and by over 1.00\% on ImageNet-R. On fine-grained datasets, our method exceeds the strong baseline Engine by more than 0.50\% in Last-ACC across all three task settings on CUB200, and by over 1.90\% on Cars196. Furthermore, Figure~\ref{fig:benchmark_all} illustrates the classification accuracy achieved after completing each task for our method and baselines under different task settings ($T={5,10,20}$). The results show that our method consistently outperforms all baselines as tasks progress across all three task settings on the four datasets, highlighting its superior CIL capability.

\begin{table}[ht]
\centering

\resizebox{1\linewidth}{!}{\begin{tabular}{c|cccc}
\toprule
\multirow{2}{*}{\textbf{Module}}  & \multicolumn{2}{c}{\textbf{CIFAR100}} &  \multicolumn{2}{c}{\textbf{ImageNet-R}} \\
\cmidrule(lr){2-3} \cmidrule(lr){4-5}
 &  L-ACC & A-ACC    & L-ACC & A-ACC\\
\midrule
  & 81.25\scriptsize{$\pm$0.01} & 88.68\scriptsize{$\pm$0.26} & 81.17\scriptsize{$\pm$0.22} & 87.64\scriptsize{$\pm$0.05} \\
TDA  & 83.12\scriptsize{$\pm$0.19} & 89.88\scriptsize{$\pm$0.12} & 82.23\scriptsize{$\pm$0.08} & 88.64\scriptsize{$\pm$0.27} \\
DCAC & 83.97\scriptsize{$\pm$0.28} & 90.61\scriptsize{$\pm$0.29} & 82.87\scriptsize{$\pm$0.24} & 88.28\scriptsize{$\pm$0.20} \\
\midrule
IC$\rightarrow$OC & 84.39\scriptsize{$\pm$0.25} & 90.89\scriptsize{$\pm$0.09} & 83.00\scriptsize{$\pm$0.14} & 88.82\scriptsize{$\pm$0.04} \\
Parallel & 84.50\scriptsize{$\pm$0.16} & 90.68\scriptsize{$\pm$0.07} & 82.95\scriptsize{$\pm$0.26} & 88.35\scriptsize{$\pm$0.13} \\

\midrule

\rowcolor{gray!30} OC$\rightarrow$IC (Ours) & \textbf{85.16\scriptsize{$\pm$0.12}} & \textbf{91.03\scriptsize{$\pm$0.16}} & \textbf{83.87\scriptsize{$\pm$0.29}} & \textbf{89.06\scriptsize{$\pm$0.15}} \\

\bottomrule
\end{tabular}}
\caption{Ablation study of different calibration module implementations on CIFAR100 and ImageNet-R under the 10-task setting. `IC$\rightarrow$OC'/`parallel'/`OC$\rightarrow$IC': The order of applying the OOT and IT calibration modules to the original logits.}
\label{tab:ablation2}
\end{table}

\begin{table}[ht]
\centering
\resizebox{1\linewidth}{!}{\begin{tabular}{c|cccc}
\toprule
\multirow{2}{*}{\textbf{Module}}  & \multicolumn{2}{c}{\textbf{CIFAR100}} &  \multicolumn{2}{c}{\textbf{ImageNet-R}} \\
\cmidrule(lr){2-3} \cmidrule(lr){4-5}
 &  L-ACC & A-ACC    & L-ACC & A-ACC\\
\midrule
Train samples & 83.46\scriptsize{$\pm$0.21} & 90.45\scriptsize{$\pm$0.38} & 82.02\scriptsize{$\pm$0.44} & 88.42\scriptsize{$\pm$0.19} \\

\midrule

\rowcolor{gray!30} Test samples & \textbf{85.16\scriptsize{$\pm$0.12}} & \textbf{91.03\scriptsize{$\pm$0.16}} & \textbf{83.87\scriptsize{$\pm$0.29}} & \textbf{89.06\scriptsize{$\pm$0.15}} \\

\bottomrule
\end{tabular}}
\caption{Ablation study of different data sources for updating the OOT and IT caches on CIFAR100 and ImageNet-R under the 10-task setting. 
}
\label{tab:ablation3}
\end{table}

\begin{table}[h]
\centering
\resizebox{1\linewidth}{!}{\begin{tabular}{c|cccccc}
\toprule
\multirow{2}{*}{\textbf{Calibration}} & \multicolumn{3}{c}{\textbf{CIFAR100}} & \multicolumn{3}{c}{\textbf{ImageNet-R}} \\
\cmidrule(lr){2-4} \cmidrule(lr){5-7}
 & L-TP & L-WP & L-ACC & L-TP & L-WP & L-ACC \\
\midrule
w/o Calibration & 82.12 & 98.94 & 81.25 & 83.57 & 97.13 & 81.17 \\
\rowcolor{gray!30}
w/ Calibration & \textbf{86.58} & \textbf{98.35} & \textbf{85.16} & \textbf{86.85} & \textbf{96.57} & \textbf{83.87} \\
\bottomrule
\end{tabular}}
\caption{Impact of calibration module on task-ID prediction on CIFAR100 and ImageNet-R under the 10-task setting.}
\label{tab:task_id_prediction}
\end{table}

\subsection{Additional Ablation Study}
\label{sec:additional_ablation_study}
\noindent{\textbf{Impact of Different Calibration Module Implementation.}}
Table~\ref{tab:ablation2} presents the impact of different calibration module implementations on CIL performance. Rows 2 and 3 replace our calibration module with existing test-time calibration methods (TDA~\cite{tda} and DCAC~\cite{dcac}), respectively. Compared with Row~1 (without any calibration module), both alternatives improve CIL performance. However, our proposed calibration module (Row~6) achieves superior results. 
Rows 4 and 5 further investigate two alternative calibration orders: applying IT calibration before OOT calibration and applying both calibrations simultaneously. Among these different orders, the proposed order in Row~6, which applies OOT calibration followed by IT calibration, achieves the best performance. This ordering effectively enlarges the IT-OOT confidence gap, thereby facilitating reliable task-specific adapter selection.

\noindent{\textbf{Ablation Study of Different Data Sources for Cache Updating.}}
The original OOT and IT cache update strategy collects features and logits from test samples. We replace it with an alternative strategy that updates the OOT and IT caches using features and logits from training samples of the newly completed task $t$. The same cache update protocol is employed. The results are reported in Table~\ref{tab:ablation3}.
We observe that calibrating the adapted model's output logits using features and logits from test samples yields better CIL performance than using those from training samples. This is because the testing data stream contains samples from all classes encountered in tasks $1$ through $t$, whereas the training data only contains samples from the classes introduced in the current task $t$. Consequently, the cached test samples are more representative and diverse than the training samples, which is more beneficial for logit calibration. This validates the effectiveness of leveraging test samples in our method.

\noindent{\textbf{Impact of Calibration Module on Task-ID Prediction.}}
Experiments were conducted to verify that our calibration module improves CIL performance by enhancing task-ID prediction accuracy. Task-selection accuracy (L-TP), within-task classification accuracy (L-WP), and overall accuracy (L-ACC, \%) are evaluated on the last task under the 10-task settings of CIFAR100 and ImageNet-R. As shown in Table~\ref{tab:task_id_prediction}, on CIFAR100, calibration improves L-TP/L-WP/L-ACC from 82.12/98.94/81.25 to 86.58/98.35/85.16, respectively. The 4.46-point gain in L-TP, together with the 3.91-point gain in L-ACC, indicates that the overall improvement mainly stems from more accurate task selection.

\begin{table}[h]
\centering
\resizebox{0.8\linewidth}{!}{\begin{tabular}{cccccccc}
\toprule
\multicolumn{2}{c}{\textbf{CIFAR100}} & \multicolumn{2}{c}{\textbf{ImageNet-R}} & \multicolumn{2}{c}{\textbf{CUB200}} & \multicolumn{2}{c}{\textbf{Cars196}}  \\
\cmidrule(lr){1-2} \cmidrule(lr){3-4} \cmidrule(lr){5-6} \cmidrule(lr){7-8} 
OOT & IT & OOT & IT & OOT & IT & OOT & IT\\
\cmidrule(lr){1-8}
0.55 & 0.10 & 0.25 & 0.13 & 0.36 & 0.26 & 0.15 & 0.08  \\
\bottomrule
\end{tabular}}
\caption{Proportion of noisy cache entries (\%) in our method on four datasets (10-task).}
\label{tab:noisy_cache_entries}
\end{table}

\begin{table}[h]
\centering
\resizebox{1\linewidth}{!}{\begin{tabular}{c|cccc}
\toprule
\multirow{2}{*}{\textbf{threshold}}  & \multicolumn{2}{c}{\textbf{CIFAR100}} & \multicolumn{2}{c}{\textbf{CUB200}}  \\
\cmidrule(lr){2-3} \cmidrule(lr){4-5} 
 &  L-ACC & A-ACC & L-ACC & A-ACC\\
\midrule
Dynamic & 84.51\scriptsize{$\pm$0.54} & 90.49\scriptsize{$\pm$0.63} & 75.20\scriptsize{$\pm$0.50} & 83.85\scriptsize{$\pm$0.49} \\
Fixed (95\%) & \textbf{85.16\scriptsize{$\pm$0.12}} & \textbf{91.03\scriptsize{$\pm$0.16}}  & \textbf{75.84\scriptsize{$\pm$0.06}} & \textbf{84.26\scriptsize{$\pm$0.05}} \\
\bottomrule
\end{tabular}}
\caption{Performance of different threshold strategies for class-incremental learning on CIFAR100 and CUB200 datasets under the 10-task setting. 
}
\label{tab:threshold}
\end{table}

\begin{table}[!ht]
\centering
\resizebox{1\linewidth}{!}{\begin{tabular}{c|cccc}
\toprule
\multirow{2}{*}{\textbf{Test stream}}  & \multicolumn{2}{c}{\textbf{CIFAR100}} & \multicolumn{2}{c}{\textbf{ImgetNet-R}}  \\
\cmidrule(lr){2-3} \cmidrule(lr){4-5} 
 &  L-ACC & A-ACC & L-ACC & A-ACC\\
\midrule
TC & 84.11\scriptsize{$\pm$0.66} & 90.07\scriptsize{$\pm$0.38} & 83.37\scriptsize{$\pm$0.47} & 88.78\scriptsize{$\pm$0.79}  \\
CS & 84.03\scriptsize{$\pm$0.07} & 90.27\scriptsize{$\pm$0.63} & 83.21\scriptsize{$\pm$0.87} & 88.72\scriptsize{$\pm$0.43} \\
Random & 85.16\scriptsize{$\pm$0.12} & 91.03\scriptsize{$\pm$0.16}  & 83.87\scriptsize{$\pm$0.29} & 89.06\scriptsize{$\pm$0.15} \\
\bottomrule
\end{tabular}}
\caption{Performance of different test streams for class-incremental learning on CIFAR100 and ImageNet-R datasets under the 10-task setting. 
}
\label{tab:challenging_test_streams}
\end{table}

\begin{table}[h]
\centering
\resizebox{1\linewidth}{!}{\begin{tabular}{c|cccc}
\toprule
\multirow{2}{*}{\textbf{Order}} & \multicolumn{2}{c}{\textbf{CIFAR100}} & \multicolumn{2}{c}{\textbf{ImageNet-R}} \\
\cmidrule(lr){2-3} \cmidrule(lr){4-5}
 & L-ACC & A-ACC & L-ACC & A-ACC \\
\midrule
\textbf{LC} $\rightarrow$ \textbf{CU} & 85.12\scriptsize{$\pm$0.41} & 91.05\scriptsize{$\pm$0.23} & 83.96\scriptsize{$\pm$0.56} & 88.94\scriptsize{$\pm$0.18} \\
\textbf{CU} $\rightarrow$ \textbf{LC} & 85.16\scriptsize{$\pm$0.12} & 91.03\scriptsize{$\pm$0.16} & 83.87\scriptsize{$\pm$0.29} & 89.06\scriptsize{$\pm$0.15} \\
\bottomrule
\end{tabular}}
\caption{Impact of cache updates and Calibration Order on CIL performance on CIFAR100 and ImageNet-R under the 10-task setting.}
\label{tab:cache_order}
\end{table}

\begin{table*}[!t]
    \centering
    \resizebox{1\linewidth}{!}{
    \begin{tabular}{lcccccccc}
        \toprule
        \multirow{2}{*}{Method}
        & \multicolumn{2}{c}{CIFAR100}
        & \multicolumn{2}{c}{ImageNet-R}
        & \multicolumn{2}{c}{CUB200}
        & \multicolumn{2}{c}{Cars196} \\
        \cmidrule(lr){2-3} \cmidrule(lr){4-5}
        \cmidrule(lr){6-7} \cmidrule(lr){8-9}
        & L-AUC & A-AUC
        & L-AUC & A-AUC
        & L-AUC & A-AUC
        & L-AUC & A-AUC \\
        \midrule
        & \multicolumn{8}{c}{\textit{Memory-required methods}} \\
        iCaRL
        & 74.34\scriptsize{$\pm$0.82} & 79.54\scriptsize{$\pm$0.26}
        & 68.06\scriptsize{$\pm$1.16} & 78.46\scriptsize{$\pm$0.31}
        & 65.84\scriptsize{$\pm$2.10} & 73.24\scriptsize{$\pm$0.31}
        & 70.27\scriptsize{$\pm$1.75} & 79.25\scriptsize{$\pm$0.21} \\

        DarkER++
        & 76.46\scriptsize{$\pm$1.21} & 81.75\scriptsize{$\pm$0.41}
        & 72.60\scriptsize{$\pm$1.45} & 81.55\scriptsize{$\pm$0.43}
        & 58.34\scriptsize{$\pm$2.16} & 73.85\scriptsize{$\pm$0.49}
        & 65.65\scriptsize{$\pm$0.86} & 78.38\scriptsize{$\pm$0.30} \\

        PROOF
        & 71.48\scriptsize{$\pm$0.38} & 72.32\scriptsize{$\pm$0.05}
        & 64.20\scriptsize{$\pm$2.18} & 66.95\scriptsize{$\pm$0.38}
        & 64.50\scriptsize{$\pm$1.13} & 72.07\scriptsize{$\pm$0.23}
        & 65.85\scriptsize{$\pm$0.84} & 73.62\scriptsize{$\pm$0.26} \\

        \midrule
        & \multicolumn{8}{c}{\textit{Memory-free methods}} \\
        ZS-CLIP
        & 73.86 & 78.81
        & 75.25 & 78.76
        & 61.31 & 65.38
        & 58.59 & 65.41 \\

        L2P
        & 78.89\scriptsize{$\pm$0.79} & 81.08\scriptsize{$\pm$0.39}
        & 76.39\scriptsize{$\pm$0.41} & 81.86\scriptsize{$\pm$0.10}
        & 69.48\scriptsize{$\pm$1.36} & 76.94\scriptsize{$\pm$0.42}
        & 70.07\scriptsize{$\pm$0.85} & 78.77\scriptsize{$\pm$0.43} \\

        Dual-P
        & 79.73\scriptsize{$\pm$0.88} & 82.26\scriptsize{$\pm$0.20}
        & 76.23\scriptsize{$\pm$0.41} & 82.53\scriptsize{$\pm$0.14}
        & 69.93\scriptsize{$\pm$0.52} & 76.83\scriptsize{$\pm$0.06}
        & 72.21\scriptsize{$\pm$0.73} & 79.88\scriptsize{$\pm$0.20} \\

        CODA-P
        & 77.79\scriptsize{$\pm$1.41} & 80.95\scriptsize{$\pm$0.04}
        & 75.05\scriptsize{$\pm$1.64} & 80.74\scriptsize{$\pm$0.32}
        & 69.36\scriptsize{$\pm$0.60} & 73.53\scriptsize{$\pm$0.31}
        & 67.18\scriptsize{$\pm$0.67} & 75.40\scriptsize{$\pm$0.34} \\

        MOECIL
        & 75.17\scriptsize{$\pm$1.73} & 81.17\scriptsize{$\pm$0.51}
        & 77.02\scriptsize{$\pm$0.77} & 83.17\scriptsize{$\pm$0.14}
        & 63.40\scriptsize{$\pm$1.81} & 68.20\scriptsize{$\pm$0.66}
        & 57.09\scriptsize{$\pm$0.35} & 69.21\scriptsize{$\pm$0.25} \\

        EASE
        & 86.69\scriptsize{$\pm$0.12} & 88.83\scriptsize{$\pm$0.04}
        & 78.57\scriptsize{$\pm$0.13} & 84.84\scriptsize{$\pm$0.11}
        & 67.34\scriptsize{$\pm$0.02} & 73.89\scriptsize{$\pm$0.01}
        & 71.66\scriptsize{$\pm$0.14} & 77.72\scriptsize{$\pm$0.04} \\

        Lang-CL
        & 86.95\scriptsize{$\pm$0.84} & 89.93\scriptsize{$\pm$0.14}
        & 81.88\scriptsize{$\pm$0.51} & 87.75\scriptsize{$\pm$0.40}
        & 68.94\scriptsize{$\pm$0.44} & 77.63\scriptsize{$\pm$0.29}
        & 72.37\scriptsize{$\pm$0.11} & 81.18\scriptsize{$\pm$0.18} \\

        Fine-CL
        & 86.56\scriptsize{$\pm$0.34} & 89.40\scriptsize{$\pm$0.21}
        & 82.34\scriptsize{$\pm$0.16} & 88.04\scriptsize{$\pm$0.15}
        & 69.21\scriptsize{$\pm$0.83} & 77.90\scriptsize{$\pm$0.26}
        & 72.49\scriptsize{$\pm$0.40} & 80.89\scriptsize{$\pm$0.31} \\

        SD-LoRA
        & 78.50\scriptsize{$\pm$1.68} & 82.59\scriptsize{$\pm$0.61}
        & 75.99\scriptsize{$\pm$1.27} & 80.69\scriptsize{$\pm$1.55}
        & 66.82\scriptsize{$\pm$2.82} & 75.67\scriptsize{$\pm$0.80}
        & 70.91\scriptsize{$\pm$0.17} & 78.59\scriptsize{$\pm$0.30} \\

        MG-CLIP
        & 81.88\scriptsize{$\pm$0.52} & 86.16\scriptsize{$\pm$0.40}
        & 79.92\scriptsize{$\pm$0.45} & 84.47\scriptsize{$\pm$0.24}
        & 67.62\scriptsize{$\pm$0.20} & 75.41\scriptsize{$\pm$0.36}
        & 71.85\scriptsize{$\pm$0.49} & 79.41\scriptsize{$\pm$0.42} \\

        Engine
        & 78.70\scriptsize{$\pm$0.52} & 84.03\scriptsize{$\pm$0.44}
        & 77.93\scriptsize{$\pm$0.36} & 83.93\scriptsize{$\pm$0.26}
        & 69.68\scriptsize{$\pm$0.17} & 76.65\scriptsize{$\pm$0.18}
        & 72.05\scriptsize{$\pm$0.12} & 78.28\scriptsize{$\pm$0.11} \\

        LfI
        & 80.39\scriptsize{$\pm$0.73} & 88.94\scriptsize{$\pm$0.29}
        & 77.47\scriptsize{$\pm$0.68} & 82.90\scriptsize{$\pm$0.29}
        & 64.52\scriptsize{$\pm$0.66} & 74.89\scriptsize{$\pm$0.37}
        & 70.80\scriptsize{$\pm$1.12} & 78.51\scriptsize{$\pm$0.69} \\

        \midrule
        \rowcolor{gray!30}
        \textbf{Ours}
        & \textbf{88.16\scriptsize{$\pm$0.36}} & \textbf{90.37\scriptsize{$\pm$0.36}}
        & \textbf{84.52\scriptsize{$\pm$0.15}} & \textbf{88.79\scriptsize{$\pm$0.17}}
        & \textbf{70.07\scriptsize{$\pm$0.12}} & \textbf{78.51\scriptsize{$\pm$0.12}}
        & \textbf{74.69\scriptsize{$\pm$0.27}} & \textbf{81.49\scriptsize{$\pm$0.13}} \\
        \bottomrule
    \end{tabular}}
    \caption{Continual OOD detection performance of different methods on four datasets with $T=10$.}
    \label{tab:ood-t10}
\end{table*}

\begin{figure*}[!htb]
    \centering
    \includegraphics[width=1\linewidth]{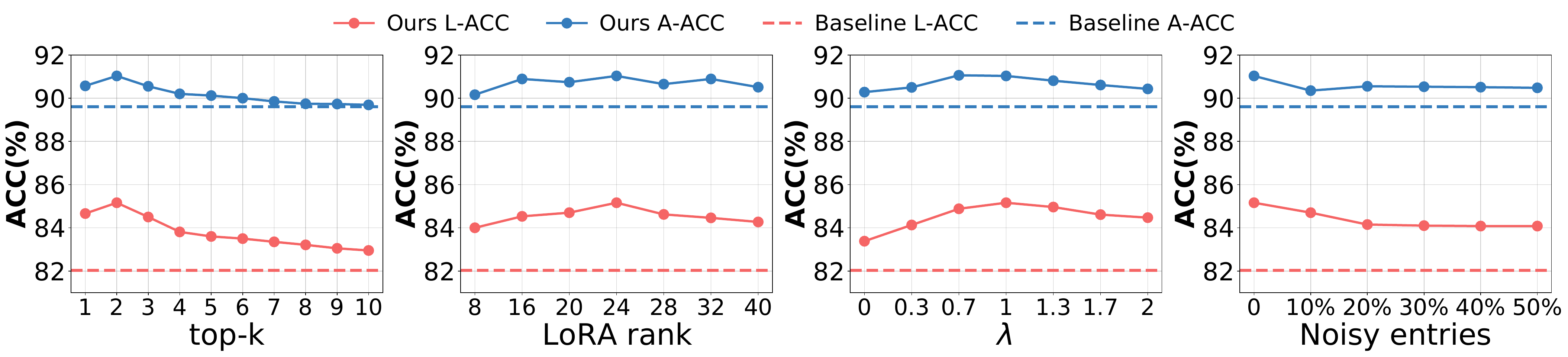}
    \caption{Additional sensitivity study of hyper-parameters.
    }
    \label{fig:sensitivity_main2}

\end{figure*}

\subsection{Additional Sensitivity Study}
\label{sec:sensitivity}
\noindent{\textbf{Impact of Additional Hyperparameters.}}
Additional hyperparameter sensitivity was evaluated under the CIFAR100 10-task setting. The evaluated hyperparameters include the top-$k$ values for mask matrices $\mathbf{M}_{\tau}^{O}$ and $\mathbf{M}_{\tau}^{I}$ ($\tau \in [t]$), the LoRA rank, and the balance coefficient $\lambda$. The result is shown in Figure~\ref{fig:sensitivity_main2} (the first three subfigures).
Regarding the hyperparameter top-$k$, Last-ACC and Avg-ACC gradually decline as $k$ increases. Note that when $k=10$, both $\mathbf{M}_{\tau}^{O}$ and $\mathbf{M}_{\tau}^{I}$ become all-one matrices, which is equivalent to removing the masking operation (i.e., an ablation of $\mathbf{M}_{\tau}^{O}$ and $\mathbf{M}_{\tau}^{I}$). The result suggest that the mask matrices $\mathbf{M}_{\tau}^{O}$ and $\mathbf{M}_{\tau}^{I}$ are beneficial during calibration. 
When the LoRA rank varies within $\{8,16,20,24,28,32,40\}$, Last-ACC fluctuates within 1.16\% and Avg-ACC within 0.87\%. 
When $\lambda$ varies within $\{0.3,0.7,1,1.3,1.7,2\}$, the fluctuation of Last-ACC remains within 1.03\%, and that of Avg-ACC remains within 0.60\%. Notably, when $\lambda=0$, which corresponds to ablating the visual prototype component, both Last-ACC and Avg-ACC drop noticeably. This observation demonstrates the effectiveness of incorporating visual prototypes to assist model inference.
Overall, our method exhibits strong robustness to the selection of hyperparameters.

\noindent{\textbf{Impact of Noisy Cache Entries.}}
We evaluate our method’s robustness by quantifying noisy cache entries: high-entropy IT samples incorrectly stored in the OOT cache, and high-predicted-probability OOT samples mistakenly kept in the IT cache.
As shown in Table~\ref{tab:noisy_cache_entries}, such noisy entries at the final task (worst case) account for only marginal fractions of the OOT and IT caches, validating the effective noise filtering of the FIFO strategy. We further validate robustness by injecting noisy entries at ratios of 10\%-50\% for each class in both OOT and IT caches. As shown in the last subfigure of Figure~\ref{fig:sensitivity_main2}, our model yields a Last-ACC fluctuation within {1.08\%} on CIFAR100 (10-task) and still surpasses the optimal baseline (Fine-CL). This stems from the per-class multi-sample caching and similarity-weighted aggregation calibration strategies, which alleviate the adverse effects of noisy entries and guarantee strong robustness of our method.

\noindent{\textbf{Impact of Dynamic Thresholding Strategy.}}
We further adopted the dynamic thresholding strategy proposed by OWTTT~\cite{OWTTT} to replace the fixed threshold in our method. Experiments were conducted on the CIFAR100 and CUB200 datasets under the 10-task setting. As shown in Table~\ref{tab:threshold}, our method adopting the dynamic threshold strategy achieves marginally lower Last-ACC and Avg-ACC compared with the fixed threshold strategy. This demonstrates that fixed thresholds achieve competitive CIL performance with a more straightforward implementation.

\noindent{\textbf{Impact of Irregular Test Data Streams.}}
Furthermore, we evaluate the robustness of our method to irregular test stream ordering on CIFAR100 and ImageNet-R (10-task) under two challenging settings: Temporally-Correlated (TC), where test samples from the same class arrive consecutively; and Class-Skewed (CS), where a small subset of classes dominates the early stream while other classes are gradually introduced later, creating a temporally imbalanced class distribution. In addition, all experiments were conducted using three random seeds, corresponding to different sample orders in the test stream. As shown in Table~\ref{tab:challenging_test_streams},
our method achieves {84.11\%} and {84.03\%} Last-ACC under the temporally-correlated and class-skewed settings, respectively, which are close to the {85.16\%} obtained under random ordering and still outperform the best baseline (Fine-CL, 82.03\%). Moreover, the standard deviation across the three seeds remains below 0.87\% under all three test stream settings, demonstrating that our method is robust to challenging test streams and insensitive to variations in sample ordering.

\noindent{\textbf{Impact of Cache Updates and Calibration Order.}}
Experiments were conducted to investigate the impact of the order of cache updates (CU) and calibration (LC) on the CIL performance of our method. The reversed order of OOT and IT cache updates and calibration (LC $\rightarrow$ CU) was evaluated on CIFAR100 and ImageNet-R with (T=10). As shown in Table~\ref{tab:cache_order}, the LC $\rightarrow$ CU order achieves an L-ACC of 85.12\% on CIFAR100, close to the 85.16\% achieved by the CU $\rightarrow$ LC order. This indicates that calibration is largely insensitive to the operation order. Although test samples to be calibrated may enter the cache before calibration in the CU $\rightarrow$ LC order, potentially introducing self-calibration, this has little impact on our method because the cache contains sufficient samples and no individual sample dominates the similarity weights.
\color{black}

\subsection{Additional Generalizability Study}
We further evaluate the continual out-of-distribution (OOD) detection performance of different CIL methods. Specifically, after the model completes the learning of task $t$, all $C_t$ classes learned so far are treated as in-distribution (ID) classes, while the classes from subsequent unseen tasks are regarded as OOD classes. For OOD detection evaluation, we use the well-known MSP~\cite{msp} method to obtain OOD scores and evaluate the detection performance using the area under the receiver operating characteristic curve (AUC). We report two metrics, Last-AUC (L-AUC) and Avg-AUC (A-AUC), which are defined similarly to Last-ACC and Avg-ACC, respectively.

Table~\ref{tab:ood-t10} presents the continual OOD detection performance of our method and baselines on four datasets under the 10-task setting. The results show that our method consistently outperforms existing baselines across both coarse-grained and fine-grained datasets. In particular, compared with the strong baseline Fine-CL, our method improves Last-AUC by 1.60\%, 2.18\%, 0.86\%, and 2.20\% on CIFAR100, ImageNet-R, CUB200, and Cars196, respectively. This indicates that our method not only demonstrates strong continual learning capability but also maintains the ability to continuously detect data from unseen classes, highlighting its robust generalization performance.

\subsection{Further Analysis}
\noindent{\textbf{Impacts of Cache Initialization, Update Strategies and Warm-Up Analysis.}} 
To evaluate the impacts of cache initialization and update strategies on CIL performance of our method, we conduct comparative experiments. We adopt the \textbf{C-Init} initialization strategy, which initializes the current IT cache with high-probability cropped samples and all OOT caches with high-entropy cropped samples via current task IT training data, and compare it with \textbf{Empty} cache initialization. For cache update, we adopt the \textbf{RL} strategy, which replaces the lowest-entropy samples in OOT caches and the lowest-predicted-probability samples in IT caches, and compare it with the \textbf{FIFO} strategy. We record the per-batch test accuracy of the first 40 batches in the final task to analyze our method’s warm-up trend.

\begin{figure}[!ht]
    \centering
    \includegraphics[width=1\linewidth]{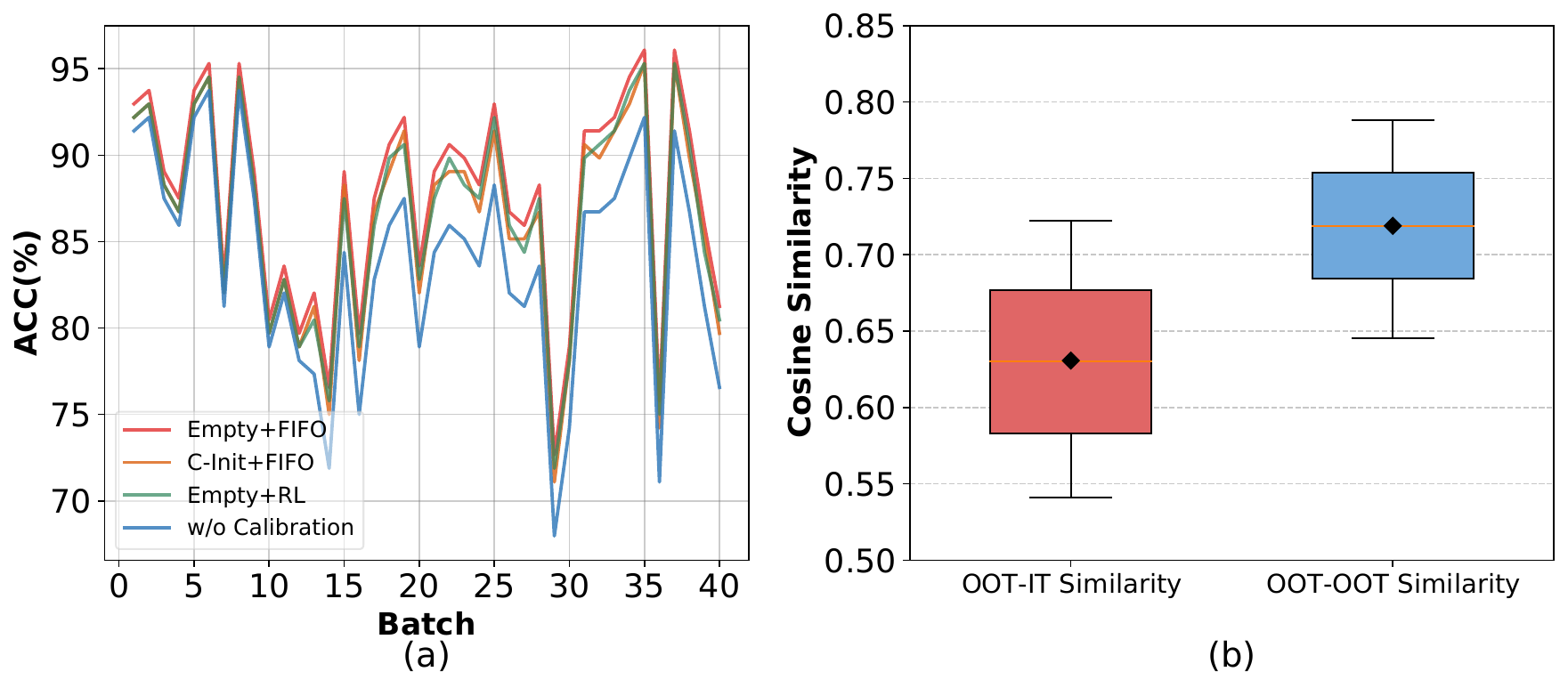}
    \caption{(a) Test accuracy of the first 40 batches under various cache strategies at the final task on CIFAR100 (10-task). (b) Comparison of visual similarity between cached OOT samples and testing IT samples, as well as between cached OOT samples and testing OOT samples on CIFAR100 under the 10-task setting.}
    \label{fig:further_analysis}
\end{figure}

As shown on the left of Figure~\ref{fig:further_analysis}, our method with the Empty+FIFO combination outperforms all other combinations. In terms of cache initialization, the C-Init strategy initializes the caches with training samples before inference, which cannot accurately reflect the incoming test distribution. As a result, the OOT and IT caches contain less representative samples, leading to less reliable calibration for early test samples. In terms of cache update, the FIFO strategy enables the model to capture recent IT/OOT distribution patterns and provide timely information for effective logit calibration. Compared with the no-calibration baseline, our method achieves an average improvement of {1.80\%} in early-stage accuracy (before the 12th batch). Stable performance gains emerge after the short warm-up stage, with the improvement reaching {3.12\%-4.69\%} during the 20th-40th batches. These results confirm that our method has stable early-sample performance and maintains strong cold-start robustness.

\noindent{\textbf{Validation of the Visual Similarity Assumption for OOT Samples of the Same Predicted Class.}}
After the training of the final task $T$, we compute the visual similarities between the stored samples of the predicted class $k$ ($k \in [c_{\tau}]$) in the OOT cache of the $\tau$-th task ($\tau \in [T]$) and two groups of test images (among 10,000 test images across 10 tasks): (1) test images with predicted class $k$ belonging to task $\tau$ (i.e. IT samples), and (2) test images with predicted class $k$ but not belonging to task $\tau$ (i.e. OOT samples). The similarity distributions are illustrated using box plots on the right of Figure~\ref{fig:further_analysis}.
The results show that the similarity between the cached OOT samples and OOT test samples is higher than that between the cached OOT samples and IT test samples.

\begin{table*}[ht]
    \centering
    \resizebox{1\linewidth}{!}{
    \begin{tabular}{lcccccccccc}
        \toprule
        \textbf{Method} & \textbf{Task 1} & \textbf{Task 2} & \textbf{Task 3} & \textbf{Task 4} & \textbf{Task 5} & \textbf{Task 6} & \textbf{Task 7} & \textbf{Task 8} & \textbf{Task 9} & \textbf{Task 10} \\ 
        \midrule
        \multicolumn{11}{c}{\textbf{Time (minute)}} \\
        PROOF  & 2.70 & 3.73 & 3.73 & 3.77 & 3.81 & 3.85 & 3.87 & 3.92 & 3.92 & 3.99  \\
        MOECIL  & 9.68 & 9.53 & 9.58 & 9.55 & 9.60 & 9.49 & 9.52 & 9.55 & 9.59 & 9.59  \\
        Lang-CL & 17.67 & 17.76 & 17.69 & 17.68 & 17.79 & 17.80 & 17.84 & 17.88 & 17.80 & 17.81  \\
        Fine-CL & 15.84 & 16.14 & 15.87 & 15.74 & 15.72 & 15.78 & 15.80 & 15.83 & 15.87 & 15.92  \\
        \rowcolor{gray!30}
        Ours & 8.47 & 8.49 & 8.49 & 8.49 & 8.48 & 8.49 & 8.50 & 8.47 & 8.48 & 8.49  \\
        \midrule
        \multicolumn{11}{c}{\textbf{Inference time (second)}} \\
        PROOF	& 13.04 & 13.54 & 13.59 & 13.59 & 13.77 & 13.72 & 14.07 & 14.86 & 15.04 & 15.15 \\
        
        MOECIL	& 15.84 & 16.16 & 16.54 & 16.89 & 17.32 & 17.68 & 18.13 & 18.50 & 18.91 & 19.53 \\
        
        Lang-CL	& 16.70 & 16.96 & 17.25 & 17.58 & 17.83 & 18.24 & 18.72 & 19.09 & 19.34 & 19.65 \\

        Fine-CL& 16.87 & 17.16 & 17.52 & 17.87 & 18.00 & 18.36 & 18.77 & 19.00 & 19.36 & 19.78 \\
        \rowcolor{gray!30}
        Ours w/o Calibration & 15.39 & 15.65 & 15.98 & 16.26 & 16.68 & 17.08 & 17.46 & 17.88 & 18.16 & 18.49 \\
        
        \rowcolor{gray!30}
        Ours w/ Calibration  & 15.39 & 15.68 & 16.06 & 16.34 & 16.76 & 17.15 & 17.48 & 17.94 & 18.19 & 18.56 \\

        \rowcolor{gray!30}
        Calibration stage & --- & 0.03 & 0.08 & 0.08 & 0.08 & 0.07 & 0.02 & 0.07 & 0.04 & 0.07 \\

        \bottomrule
    \end{tabular}}
    
    \caption{Comparison of training time and inference time among different CLIP-based methods on CIFAR100 under the 10-task setting. Note that PROOF requires storing small data for each old class.}
    \label{tab:overhead}
\end{table*}

\color{black}

\begin{figure}[!ht]
  \centering
  \includegraphics[width=1\linewidth]{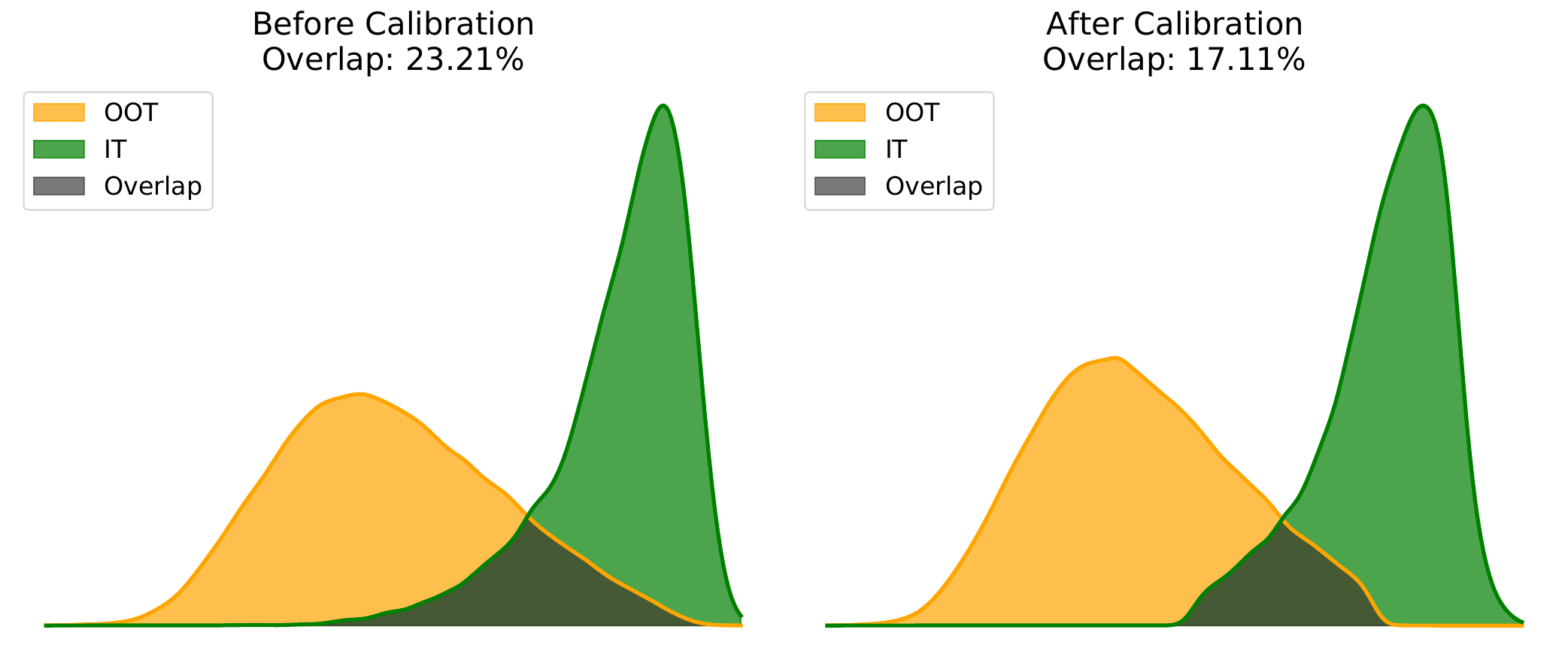}
  \caption{Distributions of maximum logits for IT and OOT task classes across all test samples, shown before and after calibration on CIFAR100 under the 10-task setting.}
  \label{fig:score}
\end{figure}

\noindent{\textbf{Effectiveness of the Test-Time Calibration Module.}}
To further gain insights into the underlying mechanisms behind the effectiveness of the test-time calibration module, we collect each test image's maximum logit $\max_{k\in [c_{\tau}]}\mathbf{{p}}_{\tau}[k]$ of the classes in IT task $\tau$, as well as its maximum logit $\max_{k \in [c_s]}\mathbf{{p}}_{s}[k]$ of classes from OOT tasks $s\neq \tau$. Then,  the frequency distributions of the maximum logits of 10,000 test images across 10 tasks before and after calibration are plotted in Figure~\ref{fig:score}.
A smaller overlap between the frequency distributions of maximum logits from IT and OOT tasks indicates a larger IT-OOT confidence gap. As shown in Figure~\ref{fig:score}, after the two-stage calibration, the overlap decreases from 23.21\% to 17.11\%, suggesting that the proposed calibration module effectively enlarges the IT-OOT confidence gap.

\noindent{\textbf{Computational Overhead.}}
Experiments were conducted to evaluate the computational overhead of the proposed method under the CIFAR100 10-task setting, including training time and inference time. Specifically, we compared our approach with four CLIP-based continual learning methods that adopt task-specific adapter fine-tuning, namely PROOF~\cite{proof}, MOECIL~\cite{moecil}, Lang-CL~\cite{lang_cl}, and Fine-CL~\cite{fine_cl}.

Table~\ref{tab:overhead} shows that the training time of our method ranks second only to PROOF for each task, while remaining nearly constant across tasks. This is because, when learning each new task, our method only fine-tunes the current task-specific adapter using the corresponding task data, without requiring additional synthesized image or text data for joint training.

For inference efficiency, although our method assigns a separate set of adapters for each task, the overall inference time grows slowly with the number of tasks and can be further reduced through parallel inference. Additionally, our method ranks second only to PROOF in inference time. Furthermore, as shown in the “Calibration Stage” row, the proposed calibration module introduces only about 0.07 seconds of overhead at the final task, accounting for approximately 0.38\% of the total inference time. This indicates that the calibration stage has only a marginal impact on the overall inference cost. These results demonstrate that our method exhibits good scalability in continual learning scenarios.

Regarding parameter growth, our method introduces only one set of LoRA adapters (1.47M) per task. This accounts for only a small fraction of the total CLIP parameters (151M) and is substantially lower than the per-task parameter growth of Lang-CL (3.98M) and Fine-CL (6.64M). Furthermore, parameter growth can be controlled by fixing the total LoRA rank budget $d$ and distributing it across tasks (e.g., assigning each task a rank of $d/T$). Therefore, our method exhibits good scalability with controllable parameter growth.

Regarding storage overhead, our method requires $c_t \times 40$ 512-dimensional feature vectors and $c_t$-dimensional logits per task, where $c_t$ is the number of learned classes in task $t$, and 40 represents 20 samples per class in each OOT and IT cache. These entries are discarded after each task's testing. In addition, each task stores $c_t$ 512-dimensional visual prototypes, which account for only a small fraction of the total storage. In contrast, classical replay methods~\cite{replay1,icarl} retain a large number of original RGB images (e.g., 400 images for the CUB200 dataset), resulting in substantial memory consumption. Moreover, pseudo-feature replay-based methods~\cite{hide_prompt,slca} maintain a 512-dimensional mean vector and a $512 \times 512$ covariance matrix for each class. Although these methods store fewer feature vectors than ours, their covariance matrices incur substantially higher storage overhead. Hence, our method is more storage-efficient.


Overall, these results demonstrate that our method achieves a favorable balance between CIL performance and the associated computational overhead.

\section{Algorithms}
\renewcommand\thesubsection{F.\arabic{subsection}}
The testing pipeline of the proposed method is summarized in Algorithm~\ref{alg:calibration}. Specifically, the input image is first encoded by the CLIP backbone equipped with the adapter of the $\tau$-th ($\tau \in [t]$) task, producing the output logits for each class associated with task $\tau$ (Lines 2-6). The logits are then sequentially processed by the OOT calibration module (Lines 7–20) and the IT calibration module (Lines 21–34). Finally, the calibrated logits from tasks 1 to $t$ are concatenated and returned (Line 36) as the final prediction output.

\begin{algorithm*}[!t]
\small
\caption{Test-time calibration for a single test sample in task $t$}
\label{alg:calibration}
\begin{algorithmic}[1]
\REQUIRE 
Test sample $\mathbf{x}$, 
adapted CLIP image encoder $\{f^{vis}_{\tau}\}^{t}_{\tau=1}$, 
adapted CLIP text encoder $\{f^{text}_{\tau}\}^{t}_{\tau=1}$, 
OOT cache feature sets $\{\{ {\mathcal{F}}_{\tau,k}^{O}\}^{c_{\tau}}_{k=1}\}^{t}_{\tau=1}$, 
OOT cache logit sets $\{\{ {\mathcal{P}}_{\tau,k}^{O}\}^{c_{\tau}}_{k=1}\}^{t}_{\tau=1}$, 
IT cache feature sets $\{\{ {\mathcal{F}}_{\tau,k}^{I}\}^{c_{\tau}}_{k=1}\}^{t}_{\tau=1}$, 
IT cache logit sets $\{\{ {\mathcal{P}}_{\tau,k}^{I}\}^{c_{\tau}}_{k=1}\}^{t}_{\tau=1}$,
OOT entropy threshold $\{\delta_{O}(\tau)\}^{t}_{\tau=1}$,
IT maximum logit threshold $\{\{\delta_{I}(\tau,k)\}^{c_{\tau}}_{k=1}\}^{t}_{\tau=1}$,
OOT correction factor $\alpha_{O}$, IT correction factor $\alpha_{I}$,
top-$k$, $\lambda$
\FOR{$\tau$ in \{1,2,...,t\}}
    \STATE $\mathbf{z}_{\tau} \leftarrow f_{\tau}^{vis}(\mathbf{x})$
    \FOR{$k \in \{1,2,...,c_{\tau}\}$}
        \STATE ${p}_{\tau ,k}\left( \mathbf{x} \right) \leftarrow \cos \left( f^{vis}_{\tau}\left( \mathbf{x} \right) ,f_{\tau}^{text}\left( \mathbf{w}_{\tau ,k} \right) \right) +\lambda \cos \left( f^{vis}_{\tau}\left( \mathbf{x} \right) ,\mathbf{g}_{\tau ,k} \right)$
    \ENDFOR
    \STATE $\mathbf{p}_{\tau}=\left[ p_{\tau ,1},p_{\tau ,2},...,p_{\tau ,c_{\tau}} \right]^{\top} \in \mathbb{R}^{c_{\tau}}$
    \STATE \textbf{OOT Cache Update:}
    \IF{$\text{H}\left( \sigma(\mathbf{p}_{\tau}) \right) >\delta_{O}\left( \tau \right) $}
        \STATE ${c}=\text{arg}\max_{k\in [c_{\tau}]} {\mathbf{p}}_{\tau}[k] $ 
        \IF{${\mathcal{F}}_{\tau,c}^{O} $ is full or ${\mathcal{P}}_{\tau,c}^{O} $ is full}
            \STATE Remove the oldest OOT feature and its corresponding logits from ${\mathcal{F}}_{\tau,c}^{O} $ and ${\mathcal{P}}_{\tau,c}^{O} $, respectively.
        \ENDIF
        \STATE Append $\mathbf{z}_{\tau}$ to ${\mathcal{F}}_{\tau,c}^{O} $ and append $\mathbf{p}_{\tau}$ to ${\mathcal{P}}_{\tau,c}^{O} $
    \ENDIF
    \STATE \textbf{OOT Logit Calibration:}
    \STATE Construct the key matrix $\mathbf{F}_{\tau}^{O}\in \mathbb{R}^{d\times N^{O}_{\tau}}$ by stacking all feature vectors contained in $\left\{ {\mathcal{F}}_{\tau,k}^{O} \right\} _{k=1}^{c_{\tau}}$ 
    \STATE Construct the value matrix $\mathbf{P}_{\tau}^{O}\in \mathbb{R}^{c_{\tau}\times N^{O}_{\tau}}$ by stacking all logit vectors contained in $\left\{ {\mathcal{P}}_{\tau,k}^{O} \right\} _{k=1}^{c_{\tau}}$.  
    \STATE Construct mask matrix $\mathbf{M}_{\tau}^{O} \in \{0,1\}^{c_{\tau}\times N^{O}_{\tau}}$ such that only top-$k$ entries in each OOT logits of $\mathbf{P}_{\tau}^{O}$ are 1
    \STATE $\mathbf{p}^{O}_{\tau}=-\alpha_{O}\left( \mathbf{P}_{\tau}^{O}\odot \mathbf{M}_{\tau}^{O} \right) \sigma \left( \left( \mathbf{F}_{\tau}^{O} \right)^{\top} \mathbf{z}_{\tau} \right)$
    \STATE $\mathbf{\hat{p}}_{\tau}=\mathbf{p}_{\tau}+\mathbf{p}^{O}_{\tau}$

    \STATE \textbf{IT Cache Update:}
    \STATE $\hat{c}=\text{arg}\max_{k\in [c_{\tau}]} \mathbf{\hat{p}}_{\tau}[k]$
    \IF{$\max_{k\in [c_{\tau}]} \left( \sigma(\mathbf{\hat{p}}_{\tau})[k] \right) >\delta_{I}\left( {\tau},\hat{c} \right)$}
        \IF{${\mathcal{F}}_{\tau,\hat{c}}^{I} $ is full or ${\mathcal{P}}_{\tau,\hat{c}}^{I} $ is full}
            \STATE Remove the oldest IT feature and its corresponding logits from ${\mathcal{F}}_{\tau,\hat{c}}^{I} $ and ${\mathcal{P}}_{\tau,\hat{c}}^{I} $, respectively.
        \ENDIF
        \STATE Append $\mathbf{z}_{\tau}$ to ${\mathcal{F}}_{\tau,\hat{c}}^{I} $ and append $\mathbf{\hat{p}}_{\tau}$ to ${\mathcal{P}}_{\tau,\hat{c}}^{I} $
    \ENDIF
    \STATE \textbf{IT Logit Calibration:}
    \STATE Construct the key matrix $\mathbf{F}_{\tau}^{I}\in \mathbb{R}^{d\times N^{I}_{\tau}}$ by stacking all feature vectors contained in $\left\{ {\mathcal{F}}_{\tau,k}^{I} \right\} _{k=1}^{c_{\tau}}$. 
    \STATE Construct the value matrix $\mathbf{P}_{\tau}^{I}\in \mathbb{R}^{c_{\tau}\times N^{I}_{\tau}}$ by stacking all logit vectors contained in $\left\{ {\mathcal{P}}_{\tau,k}^{I} \right\} _{k=1}^{c_{\tau}}$.
    \STATE Construct mask matrix $\mathbf{M}_{\tau}^{I} \in \{0,1\}^{c_{\tau}\times N^{I}_{\tau}}$ such that only top-$k$ entries in each IT logits of $\mathbf{P}_{\tau}^{I}$ are 1
    \STATE $\mathbf{p}^{I}_{\tau}=\alpha_{I}\left( \mathbf{P}_{\tau}^{I}\odot \mathbf{M}_{\tau}^{I} \right)\sigma \left( \left( \mathbf{F}_{\tau}^{I} \right)^{\top} \mathbf{z}_{\tau} \right)$
    \STATE $\mathbf{\tilde{p}}_{\tau}=\mathbf{\hat{p}}_{\tau}+\mathbf{p}^{I}_{\tau}$
\ENDFOR
\RETURN $\mathbf{\tilde{p}}_{overall} = [\mathbf{\tilde{p}}_{1}^{\top},\mathbf{\tilde{p}}_{2}^{\top},...,\mathbf{\tilde{p}}_{t}^{\top}]^{\top} \in \mathbb{R}^{C_t}$
\ENSURE $\mathbf{\tilde{p}_{overall}} $
\end{algorithmic}
\end{algorithm*}

\end{document}